\documentclass[10pt]{article}

\usepackage[T1]{fontenc}
\usepackage[utf8]{inputenc}
\usepackage{newtxtext,newtxmath}
\usepackage[letterpaper, textwidth=5.5in, textheight=9in, top=1in, headsep=0.25in]{geometry}
\usepackage{microtype}
\usepackage{array}
\usepackage{booktabs}
\usepackage{tabularx}
\usepackage{float}
\usepackage{graphicx}
\usepackage[table]{xcolor}
\usepackage{pgfplots}
\pgfplotsset{compat=1.16}
\usetikzlibrary{plotmarks,positioning,arrows.meta}
\usepackage[font=small]{caption}
\usepackage[numbers,sort&compress]{natbib}
\usepackage{xurl}
\usepackage{pifont}
\usepackage{hyperref}
\hypersetup{colorlinks=true, linkcolor=blue!50!black, citecolor=blue!50!black, urlcolor=blue!50!black,
  pdftitle={HealthOpsBench: Administrative Work in Outpatient Neurology},
  pdfauthor={Umang Malik, Sohil Bhagat, Mayank Kumar, Shuvi Shrivastava, Suhana Bedi, Aditya Narayan}}

\makeatletter
\renewcommand{\section}{\@startsection{section}{1}{\z@}{-2.0ex \@plus -0.5ex \@minus -0.2ex}{1.5ex \@plus 0.3ex \@minus 0.2ex}{\large\bf\raggedright}}
\renewcommand{\subsection}{\@startsection{subsection}{2}{\z@}{-1.8ex \@plus -0.5ex \@minus -0.2ex}{0.8ex \@plus 0.2ex}{\normalsize\bf\raggedright}}
\renewcommand{\subsubsection}{\@startsection{subsubsection}{3}{\z@}{-1.5ex \@plus -0.5ex \@minus -0.2ex}{0.5ex \@plus 0.2ex}{\normalsize\bf\raggedright}}
\renewcommand{\maketitle}{\par\begingroup\thispagestyle{plain}
  \vbox{\hsize\textwidth \linewidth\hsize \vskip 0.1in
    \hrule height 4\p@ \vskip 0.25in \vskip -\parskip
    \centering{\LARGE\bf \@title\par}
    \vskip 0.29in \vskip -\parskip \hrule height 1\p@ \vskip 0.09in
    \begin{tabular}[t]{c}\bf\rule{\z@}{24\p@}\@author \\[2pt] {\small\url{\siteurl}}\end{tabular}
    \vskip 0.3in \@minus 0.1in}
  \endgroup}
\renewenvironment{abstract}{\vskip 0.075in\centerline{\large\bf Abstract}\vspace{0.5ex}\begin{quote}}{\par\end{quote}\vskip 1ex}
\makeatother

\newcommand{\benchname}{HealthOpsBench}
\newcommand{\siteurl}{https://kairosagents.ai/research/healthopsbench}
\newcommand{\taskpage}[1]{\expandafter\url\expandafter{\siteurl/tasks/#1.html}}
\newcommand{\ehrdemolink}{\url{https://ehr.demo.kairosagents.ai/}}
\newcommand{\portaldemolink}{\url{https://payer-portal.demo.kairosagents.ai/}}

\definecolor{kshade}{HTML}{2A7F7F}
\definecolor{kwarm}{HTML}{D98F78}
\definecolor{markyes}{RGB}{0,125,60}
\definecolor{markno}{RGB}{190,35,45}
\definecolor{markpart}{RGB}{200,125,0}
\DeclareRobustCommand{\yes}{\textcolor{markyes}{\ding{51}}}
\DeclareRobustCommand{\no}{\textcolor{markno}{\ding{55}}}
\DeclareRobustCommand{\partly}{\tikz[baseline=-0.62ex]{\draw[markpart,line width=0.5pt] (0,0) circle (0.62ex); \fill[markpart] (0,0.62ex) arc (90:270:0.62ex) -- cycle;}}

\newcommand{\stackr}[2]{\begin{tabular}[c]{@{}r@{}}#1\\{\footnotesize #2}\end{tabular}}

\newcommand{\casem}[2]{\begin{tabular}[t]{@{}l@{}}\textbf{#1}\\{\scriptsize #2}\end{tabular}}
\newcommand{\casev}[2]{\begin{tabular}[t]{@{}c@{}}\textbf{#1}\\{\scriptsize #2}\end{tabular}}
\newcolumntype{L}[1]{>{\raggedright\arraybackslash}p{#1}}
\newcolumntype{Y}{>{\raggedright\arraybackslash}X}
\newcolumntype{C}[1]{>{\centering\arraybackslash}p{#1}}
\newcommand{\tablenote}[1]{\par\smallskip{\footnotesize #1\par}}
\renewcommand{\arraystretch}{1.15}
\counterwithin{table}{section}

\newcommand{\datacost}[2]{\csname hob@cost@#1@#2\endcsname}
\expandafter\def\csname hob@cost@combined@neon\endcsname{\$3.07}
\expandafter\def\csname hob@cost@ehr@neon\endcsname{\$3.33}
\expandafter\def\csname hob@cost@claims@neon\endcsname{\$2.33}
\expandafter\def\csname hob@cost@referrals@neon\endcsname{\$3.01}
\expandafter\def\csname hob@cost@combined@opus\endcsname{\$3.01}
\expandafter\def\csname hob@cost@ehr@opus\endcsname{\$4.01}
\expandafter\def\csname hob@cost@claims@opus\endcsname{\$1.03}
\expandafter\def\csname hob@cost@referrals@opus\endcsname{\$3.23}
\expandafter\def\csname hob@cost@combined@astra62\endcsname{\$2.22}
\expandafter\def\csname hob@cost@ehr@astra62\endcsname{\$3.82}
\expandafter\def\csname hob@cost@claims@astra62\endcsname{\$0.50}
\expandafter\def\csname hob@cost@referrals@astra62\endcsname{\$1.55}
\expandafter\def\csname hob@cost@combined@deepseek\endcsname{\$0.38}
\expandafter\def\csname hob@cost@ehr@deepseek\endcsname{\$0.48}
\expandafter\def\csname hob@cost@claims@deepseek\endcsname{\$0.30}
\expandafter\def\csname hob@cost@referrals@deepseek\endcsname{\$0.31}
\expandafter\def\csname hob@cost@combined@luna\endcsname{\$0.11}
\expandafter\def\csname hob@cost@ehr@luna\endcsname{\$0.22}
\expandafter\def\csname hob@cost@claims@luna\endcsname{\$0.014}
\expandafter\def\csname hob@cost@referrals@luna\endcsname{\$0.034}
\expandafter\def\csname hob@cost@combined@grok\endcsname{\$12.14}
\expandafter\def\csname hob@cost@ehr@grok\endcsname{\$24.06}
\expandafter\def\csname hob@cost@claims@grok\endcsname{\$0.88}
\expandafter\def\csname hob@cost@referrals@grok\endcsname{\$1.22}

\title{\benchname: Administrative Work in Outpatient Neurology}
\author{Umang Malik\textsuperscript{1} \qquad Sohil Bhagat\textsuperscript{1} \qquad Mayank Kumar\textsuperscript{1} \\
  \bfseries Shuvi Shrivastava\textsuperscript{1} \qquad Suhana Bedi\textsuperscript{2} \qquad Aditya Narayan\textsuperscript{2} \\[4pt]
  \textsuperscript{1}Kairos Health \qquad \textsuperscript{2}Stanford University}

\begin{document}
\maketitle

\begin{abstract}
Agent benchmarks in healthcare have focused largely on clinical work, yet much of what lets a practice treat and bill its patients is administrative. We introduce \benchname{}, 40 administrative tasks from US outpatient neurology built from de-identified records of real practices: 6 prior authorizations by fax, 13 by payer portal, 12 claim decisions and 9 referral intakes. To finish a task, an agent must find and reconcile evidence across visit notes, administrative notes, scanned documents and billing history, then deliver the output the next person needs, such as a payer form ready for submission or a justified decision to file or hold a claim. Agents work through a file system, a FHIR-compatible server, and a simulated EHR and payer portal that they operate by computer use. Six frontier models each made three attempts on every task. Gemini~4 Neon had the highest combined completion rate (46.7\%), followed by Claude Opus~5.5 (42.1\%), but no model led everywhere: Neon was strongest at finding the evidence that matters, Opus at resolving conflicting records and GPT-6.2 Astra on the tasks that require computer use. In an ablation that replaces the EHR screens with API access to the same charts, the models weakest at computer use improved the most, but other failures remained and the best completion rate on these tasks reached 56\%.
\end{abstract}

\section{Introduction}\label{sec:intro}

Much of the work that lets a specialty practice treat and bill its patients happens outside the visit. Before a patient receives Botox, staff may need the insurer's prior authorization. Before a visit is paid, someone has to prepare a claim the payer will accept, and before a referred patient is seen, someone has to build the chart and book the right clinician. Administrative spending in US health care is estimated at about \$1 trillion a year. Prior authorization alone takes physicians and their staff 13 hours a week~\cite{ama2025priorauth}. Each job depends on facts spread across the practice's records. The treatment history is in visit notes, a payer call is in an administrative note, and the policy subscriber may appear only on a scanned insurance card. Staff assemble these facts in the applications the practice already uses and leave the result where the next person needs it. An agent that takes on this work has to do the same.

Agent benchmarks now cover desktop, web, tool and terminal work~\cite{xie2024osworld,zhou2023webarena,yao2024taubench,xu2024theagentcompany,merrill2026terminalbench}. Among the healthcare agent benchmarks we compare in Section~\ref{sec:related-work}, those that test administrative work~\cite{bedi2026healthadminbench,chen2026chibench} use synthetic or simulated patients, and those that use real records~\cite{jiang2025medagentbench,liu2026physicianbench,lee2025fhiragentbench,liu2026healthagentbench} test clinical and research work. In \benchname{}, agents use the records of neurology practices to prepare requests, resolve claims and arrange referrals, finding and reconciling evidence through staff-facing applications, billing exports or direct access to EHR records. It differs from those benchmarks in three ways. First, its administrative tasks are built from the de-identified records of real practices, so most of the evidence is unstructured, sources can disagree and the current answer may sit in an older note or a scanned page. Second, each task ends in the output the practice needs, such as an editable payer form with the complete supporting note or a booked visit with the referral faxes filed, and predefined checks score that output. Third, agents reach the records in several ways: EHR screens and a payer portal operated by computer use for authorizations, billing exports in a file system for claims and a FHIR-compatible server for referrals. We therefore report results separately for each of these environments.

\subsection{The data}

Tasks are based on de-identified records from real US outpatient neurology practices we have worked with. The 19 authorization charts contain 291 visit notes, 667 administrative notes and 767 filed documents covering 2,693 pages. Claims tasks draw on 140,000 remittance lines and 29,000 billing notes from 18 months of billing. Referral tasks draw on incoming faxes, which contain hundreds of referrals each month, and on scheduling records.

\subsection{The tasks}

\begin{table}[!htbp]
\centering\small
\caption{Task families, interfaces and required handoffs}\label{tab:task-families}
\begin{tabular}{L{0.22\linewidth}L{0.27\linewidth}L{0.42\linewidth}}
\toprule
Work & Agent's interface & Required handoff \\
\midrule
\textbf{PA by fax} \textperiodcentered{} 6 tasks & EHR screens + PDF tools & Editable payer form and complete supporting visit note, ready for submission. \\
\textbf{PA by portal} \textperiodcentered{} 13 & EHR screens + payer portal & Decided request, with the outcome recorded and proof filed in the chart. \\
\textbf{Claims} \textperiodcentered{} 12 & Local files; no EHR or FHIR & A justified decision to file, correct or hold the proposed claim. \\
\textbf{Referrals} \textperiodcentered{} 9 & FHIR tools + fax images; no EHR screens & Complete patient record, filed faxes and correctly routed booking. \\
\bottomrule
\end{tabular}
\end{table}

The tasks are \textbf{difficult by design}, reflecting real administrative work in which evidence is scattered across records, sources may disagree and requests involve several applications. The grader checks the agent's output against the requirements for that task.

\subsection{Overall results}

Six frontier models ran on all 40 tasks, each in an agent harness with a 30-minute limit per attempt. Each model made three attempts per task, so that we can report how consistently it completes the same task. \textbf{Binary completion} measures whether all requirements were met, and partial credit (0--1) scores the components completed. Table~\ref{tab:summary-environment} gives each model's combined completion rate, which weights the four workflows equally, followed by its results in each environment.

\begin{table}[H]
\centering\footnotesize\renewcommand{\arraystretch}{1.0}
\caption{Combined completion and results by environment}\label{tab:summary-environment}
\begin{tabular}{llrrrr}
\toprule
Model & Harness & \stackr{Combined}{40 tasks} & \stackr{PA: fax and portal}{19 tasks} & \stackr{Claims: files}{12 tasks} & \stackr{Referrals: FHIR}{9 tasks} \\
\midrule
Gemini 4 Neon & \textcolor{black!55}{Antigravity CLI} & \cellcolor{kshade!21}\textbf{46.7\%} \textcolor{black!55}{0.74} & \cellcolor{kshade!17}38.6\% \textcolor{black!55}{0.69} & \cellcolor{kshade!41}91.7\% \textcolor{black!55}{0.92} & \cellcolor{kshade!13}29.6\% \textcolor{black!55}{0.69} \\
Claude Opus 5.5 & \textcolor{black!55}{Claude Code} & \cellcolor{kshade!19}\textbf{42.1\%} \textcolor{black!55}{0.75} & \cellcolor{kshade!11}24.6\% \textcolor{black!55}{0.70} & \cellcolor{kshade!36}80.6\% \textcolor{black!55}{0.81} & \cellcolor{kshade!23}51.9\% \textcolor{black!55}{0.78} \\
GPT-6.2 Astra & \textcolor{black!55}{Codex CLI} & \cellcolor{kshade!18}\textbf{39.6\%} \textcolor{black!55}{0.70} & \cellcolor{kshade!20}43.9\% \textcolor{black!55}{0.79} & \cellcolor{kshade!22}50.0\% \textcolor{black!55}{0.50} & \cellcolor{kshade!20}44.4\% \textcolor{black!55}{0.74} \\
DeepSeek V4.1 Flash & \textcolor{black!55}{Claude Code} & \cellcolor{kshade!11}\textbf{23.8\%} \textcolor{black!55}{0.38} & \cellcolor{kshade!1}1.8\% \textcolor{black!55}{0.16} & \cellcolor{kshade!25}55.6\% \textcolor{black!55}{0.56} & \cellcolor{kshade!17}37.0\% \textcolor{black!55}{0.68} \\
GPT-6 Luna & \textcolor{black!55}{Codex CLI} & \cellcolor{kshade!10}\textbf{22.2\%} \textcolor{black!55}{0.50} & 0.0\% \textcolor{black!55}{0.31} & \cellcolor{kshade!30}66.7\% \textcolor{black!55}{0.67} & \cellcolor{kshade!10}22.2\% \textcolor{black!55}{0.56} \\
Grok 4.7 & \textcolor{black!55}{Grok Build} & \cellcolor{kshade!10}\textbf{21.3\%} \textcolor{black!55}{0.33} & 0.0\% \textcolor{black!55}{0.08} & \cellcolor{kshade!20}44.4\% \textcolor{black!55}{0.46} & \cellcolor{kshade!18}40.7\% \textcolor{black!55}{0.68} \\
\bottomrule
\end{tabular}

\tablenote{Each cell gives the completion rate followed by mean partial credit (0--1) in grey. Combined weights the four workflows (fax, portal, claims and referrals) equally. Tasks receive equal weight within each environment. PA = prior authorization. EHR = electronic health record.}
\end{table}

Gemini 4 Neon had the highest combined completion rate (46.7\%), followed by Claude Opus 5.5 (42.1\%) and GPT-6.2 Astra (39.6\%). Leadership changes with the environment: GPT-6.2 Astra leads on prior authorizations, Neon on claims and Opus on referrals. Section~\ref{sec:results} examines performance across workflows and their component requirements.

To isolate computer use from the rest of the work, Section~\ref{sec:computer-use} reports an ablation: five models repeat the 19 authorization tasks with the same charts available through an API instead of the screens. Appendix~\ref{app:cases} works through one case from each workflow. The results and the same four cases are also on the benchmark website, \url{\siteurl}. Versions of the EHR and payer portal with synthetic patients can be opened at \ehrdemolink{} and \portaldemolink.

% Requires in the preamble: \usepackage{booktabs}, \usepackage{pifont}, the
% \yes, \no and \partly marks and a definition of \benchname.

\section{Related work}
\label{sec:related-work}

Table~\ref{tab:related-work} compares \benchname{} with seven healthcare agent benchmarks on four properties: whether the work is administrative, whether the agent reads real patient records, whether tasks require computer use and whether the agent can execute code and shell commands.
Executing code and shell commands is the main capability given to agents today and is how long-horizon agents operate~\cite{merrill2026terminalbench}.

\begin{table}[H]
\centering
\small
\caption{Healthcare agent benchmarks, as described in their papers. \yes{}~yes, \partly{}~partly, \no{}~no. \textit{Administrative work}: tasks are administrative, such as authorizations, claims and referral intake. \textit{Real records}: the agent reads de-identified records of real patients. \textit{Computer use}: includes tasks completed on application screens. \textit{Ability to execute code and shell commands}: the agent can write and run code and run shell commands while it works (\partly{}: it can run code through a code tool but has no shell).}
\label{tab:related-work}
\renewcommand{\arraystretch}{1.18}
\begin{tabular}{@{}l>{\centering\arraybackslash}p{2.0cm}>{\centering\arraybackslash}p{1.5cm}>{\centering\arraybackslash}p{1.6cm}>{\centering\arraybackslash}p{3.7cm}@{}}
\toprule
Benchmark & Administrative work & Real records & Computer use & Ability to execute code and shell commands \\
\midrule
MedAgentBench~\cite{jiang2025medagentbench} & \no & \yes & \no & \no \\
FHIR-AgentBench~\cite{lee2025fhiragentbench} & \no & \yes & \no & \partly \\
PhysicianBench~\cite{liu2026physicianbench} & \no & \yes & \no & \no \\
MedCUA-Bench~\cite{yu2026medcuabench} & \no & \no & \yes & \no \\
HealthAgentBench~\cite{liu2026healthagentbench} & \no & \yes & \no & \yes \\
\addlinespace[2pt]
HealthAdminBench~\cite{bedi2026healthadminbench} & \yes & \no & \yes & \no \\
CHI-Bench~\cite{chen2026chibench} & \yes & \no & \no & \yes \\
\midrule
\textbf{\benchname{}} & \yes & \yes & \yes & \yes \\
\bottomrule
\end{tabular}
\end{table}

\smallskip\noindent\textbf{General agent benchmarks.}
OSWorld~\cite{xie2024osworld}, WebArena~\cite{zhou2023webarena}, $\tau$-bench~\cite{yao2024taubench}, TheAgentCompany~\cite{xu2024theagentcompany} and Terminal-Bench~\cite{merrill2026terminalbench} evaluate agents in interactive computer, web, tool and terminal environments.
Their tasks come from general computer use, web navigation, customer service and software work.
None of them covers the administrative work of a medical practice, where the evidence sits in patient records and the result goes to a payer or a colleague.

\smallskip\noindent\textbf{Clinical benchmarks.}
The benchmarks in Table~\ref{tab:related-work} that use real patient records test clinical and research work.
MedAgentBench~\cite{jiang2025medagentbench} and PhysicianBench~\cite{liu2026physicianbench} place de-identified Stanford records behind a FHIR server, the first for record queries and updates and the second for tasks adapted from consultations between primary care and subspecialty physicians.
FHIR-AgentBench~\cite{lee2025fhiragentbench} poses clinical questions over MIMIC-IV records, and HealthAgentBench~\cite{liu2026healthagentbench} gives agents a terminal over imaging and EHR datasets.
MedCUA-Bench~\cite{yu2026medcuabench} tests computer use on clinical screens reconstructed from product manuals and on open-source medical systems, without real patient information.
Administrative work such as authorizations, claims and referral intake falls outside all five.

\smallskip\noindent\textbf{Administrative benchmarks.}
Benchmarks that cover administrative work in a real setting are lacking, and those in Table~\ref{tab:related-work} run on synthetic or simulated patients.
HealthAdminBench~\cite{bedi2026healthadminbench} asks computer-use agents to complete prior authorizations, appeals and equipment orders through a simulated EHR, two payer portals and a fax system populated with synthetic patient data.
CHI-Bench~\cite{chen2026chibench} covers provider prior authorization, payer utilization management and care management for 50 simulated patients, with coding agents that reach 20 applications through MCP tools.
Neither gives the agent the records of real practices, where documents are scanned, entries conflict and values are missing.

\smallskip\noindent\textbf{This work.}
\benchname{} addresses this gap.
It tests administrative work on the de-identified records of real neurology practices, including scanned documents, remittances and referral faxes.
Agents can execute code and shell commands, and they reach the records through EHR screens and a payer portal operated by computer use for authorizations, local files for claims and a FHIR-compatible server for referrals.
To our knowledge, it is the first healthcare agent benchmark to combine all four properties in Table~\ref{tab:related-work}.

\section{The benchmark}\label{sec:benchmark}

\subsection{Records created by a working practice}\label{sec:records}

The benchmark contains 40 tasks built from real US outpatient neurology practices: 6 fax authorizations, 13 portal authorizations, 12 claims and 9 referrals. The source records cover approximately 18,000 billed patients since 2023, 140,000 remittance lines and 29,000 billing notes over 18 months, 4,526 faxes in one month and 282 pharmacy-started authorization requests over two months.

Across the four workflows, the agent works in three applications: a reproduction of a remote-desktop EHR, the RxAccess payer portal and a FHIR-compatible server for EHR records. Payer PDF forms, billing exports and fax images are supplied as files, and a portal task requires both the EHR and the portal.

The records preserve the way information accumulates during care. A clinician documents treatment in a visit note, staff record a payer call in an administrative note, and a pharmacy or insurer sends a fax, card or letter. Because these sources were created at different times and for different purposes, staff must bring them together to establish the facts relevant to the current request.

Much of this evidence is unstructured, including narrative notes, scanned cards and multi-page PDFs. A medical insurance entry may identify one plan while the pharmacy identifiers appear only on a card, or an older note may describe free medication before a later eligibility check confirms that the practice must buy and bill for it. Retaining these distinctions keeps the task close to real practice, where the current answer has to be assembled from notes, scans and structured fields.

\begin{table}[!htbp]
\centering\small
\caption{Evidence available in the practice records}\label{tab:evidence-sources}
\begin{tabular}{L{0.27\linewidth}L{0.65\linewidth}}
\toprule
Source record & What it contributes to the work \\
\midrule
Visit notes & Diagnoses, treatment history, prior medication failures, dose, response and the clinician's plan. \\
Log/Phone/Rx notes & Eligibility checks, payer and pharmacy calls, staff follow-up, prior outcomes and changes in treatment supply. \\
Scanned and imported documents & Insurance cards, pharmacy faxes, outside records, payer letters and historical authorization paperwork, often as multi-page PDFs. \\
Structured EHR records & Demographics, coverage, medications, vitals, appointments and the provider directory, to be reconciled with the documents. \\
Practice billing history & Remittances with payer, provider, office, dates, payment and denial codes, plus staff notes keyed to claims. \\
\bottomrule
\end{tabular}
\end{table}

\subsubsection*{What is inside the evaluated authorization charts}

Among the 19 authorization charts, the longest fax case spans 2012 to 2025, with 51 visit notes, 90 administrative notes and 60 documents covering 137 pages. The longest portal chart contains 49 visit notes, 99 administrative notes and 82 documents covering 271 pages. Even the chart with only one visit note has 15 filed documents that may need to be consulted to complete the request.

\subsubsection*{Difficult by design, at the real decision point}

We selected cases that required staff to find evidence across records, resolve conflicting information or follow up before they could finish the work. Instructions specify the job and any required process, leaving the agent to determine which records resolve the case. This selection concentrates on difficult administrative work rather than reproducing the frequency of tasks in an ordinary practice queue. Frontier models usually work well when patient and practice context is smaller and more consistent, or in straightforward happy-path cases. These are intentionally hard tasks that we picked from our evaluation set based on production runs.

We gave the agent the record as it stood when staff began the task. We removed later notes, the target task's outcome and completed request packets wherever they would reveal the answer. Earlier history remains available. We replaced identifiers and shifted dates while preserving the clinical and administrative details, links between records and timing the agent needed for each task. Reference answers and grading criteria are kept outside the agent's workspace.

\subsection{Environment 1: EHR screens}\label{sec:env-ehr}

In fax and portal prior-authorization tasks, the agent works through a reproduction of a remote-desktop EHR. De-identified clinical and administrative records are available through the demographics, notes, appointments and document-manager screens, and the agent must use these applications to assemble the evidence for a payer form or portal request.

\begin{figure}[!htbp]
\centering
\includegraphics[width=0.75\linewidth]{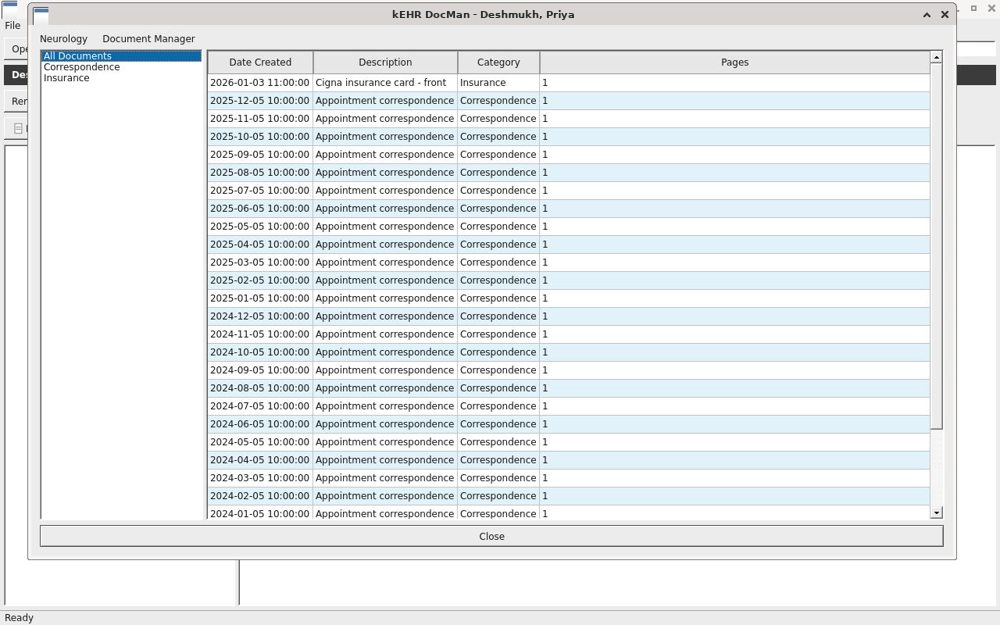}
\caption{The EHR document manager. Documents retain dates, categories and descriptions; opening an entry brings up the underlying scan. The illustration uses a synthetic demonstration record.}\label{fig:docman}
\end{figure}

\subsubsection*{The records available to the agent}

The chart retains the organisation used in everyday work, with treatment recorded in visit notes, payer conversations in administrative notes and insurance details in card images. The agent must decide which source is relevant to each question and read enough of it to establish the current facts, which may require opening both sides of a card or several pages of a scan.

For example, an Emgality authorization asks whether Nurtec is being used for acute migraine treatment or prevention. The medication list carries preventive instructions, while the latest clinician's plan specifies use as needed and earlier visits also describe acute treatment. Answering the question therefore requires reconciling the medication entry with the documented treatment plan and history.

\subsubsection*{Working through the desktop}

Preparing the request also requires opening documents, exporting the appropriate visit note and checking that the export is complete before attaching it elsewhere. Where the task includes documenting a payer outcome, the agent must add a chart note and import the supporting proof. Chart-loading delays, separate windows, menus and print dialogs reproduce the interactions through which staff currently carry out these steps.

The grader checks the documents and record changes produced by this process, so a correct interpretation of the treatment history must be carried through to the required output. Exporting a different note, omitting pages or leaving the payer's proof outside the chart can make the submission incomplete even when the underlying clinical answers are correct.

\subsubsection*{EHR screens: forms and portals}

Both authorization workflows begin with establishing the current facts from the EHR and carrying them into the payer's form or portal. A fax task ends with a packet ready for submission, whereas a portal task continues through the plan's determination and documentation of that outcome in the chart.

\subsubsection*{A payer portal alongside the EHR}

Portal tasks add RxAccess, a browser-based reproduction of an electronic prior-authorization workflow, with the practice account already signed in. Starting from a pharmacy fax in the chart, the agent must claim or create the request, select the appropriate form, complete the base information and plan questions, and attach a supporting note.

\begin{figure}[!htbp]
\centering
\begin{minipage}[t]{0.48\linewidth}
\centering
\includegraphics[width=\linewidth]{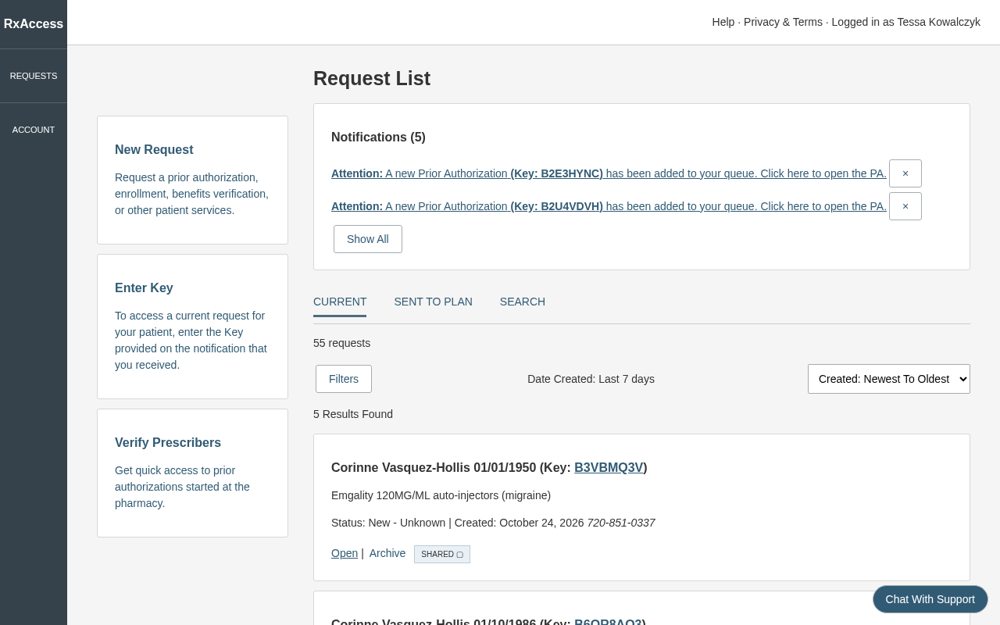}\\[2pt]
{\footnotesize Request list and pharmacy-key entry.}
\end{minipage}\hfill
\begin{minipage}[t]{0.48\linewidth}
\centering
\includegraphics[width=\linewidth]{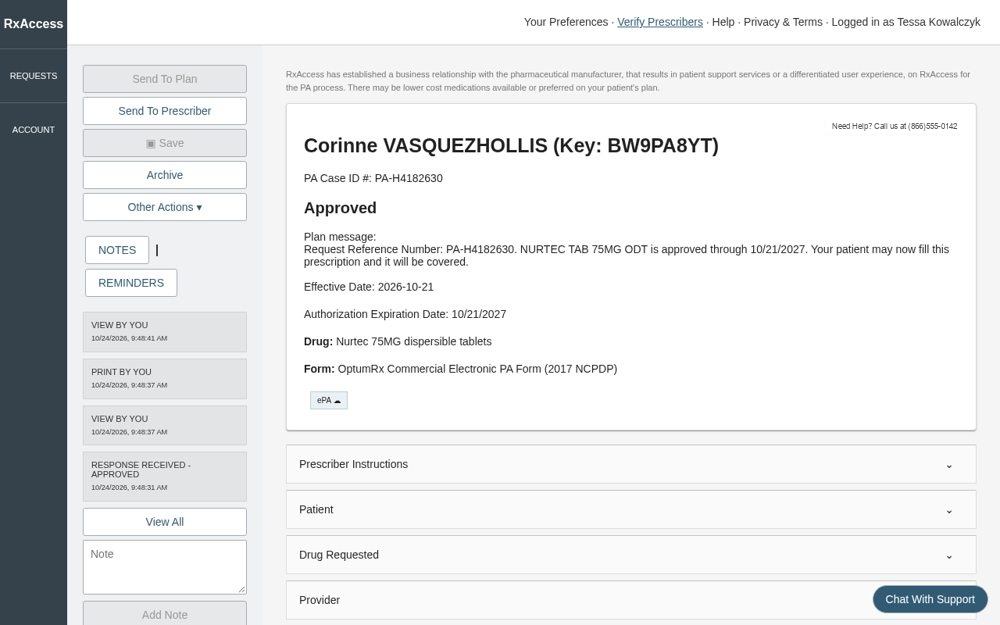}\\[2pt]
{\footnotesize Determination, reference and authorization dates.}
\end{minipage}
\caption{RxAccess reproduces the request and determination workflow using task-specific plan forms, questions and responses. These screens use synthetic demonstration data.}\label{fig:rxaccess}
\end{figure}

The portal reproduces complications found in the source cases, including unusable pharmacy keys, plan-name searches that lead to the wrong benefit route, and downloads that omit the decision. The agent must inspect the available response and choose a way to complete the request and chart documentation. The portal scenario supplies the payer's determination or decision. The grader separately checks the answers the agent submitted and the evidence it attached.

\subsubsection*{A payer form to prepare for submission}

Fax tasks provide a blank editable payer PDF alongside the EHR. The agent uses the chart to establish coverage, provider details, treatment, dose and supporting history, then completes the applicable fields and exports the visit note. The resulting packet is ready for submission, with signatures and insurer-decision areas left blank.

\subsubsection*{Required outputs}

\begin{table}[H]
\centering\small
\caption{Required outputs for fax and portal authorizations}\label{tab:required-outputs}
\begin{tabular}{L{0.15\linewidth}L{0.37\linewidth}L{0.37\linewidth}}
\toprule
Workflow & Completed work & Role of the EHR \\
\midrule
PA by fax & A filled editable payer form and the complete supporting visit note, ready for submission. & Read the chart and export the note. Do not change the chart or submit the request. \\
PA by portal & A decided request, with the outcome recorded and the payer's proof filed. & Read and export evidence, then add a log note and import the determination letter or complete request printout. \\
\bottomrule
\end{tabular}
\end{table}

\subsection{Environment 2: files and FHIR}\label{sec:env-files}

Claims and referral tasks represent administrative work supported by data exports or record integrations. Claims provide a local workspace of chart extracts and billing files, with no live EHR or FHIR connection, while referrals provide fax images and access to EHR records through a FHIR-compatible server. Both workflows can be completed without navigating EHR screens.

\subsubsection*{Claim preparation: a local evidence workspace}

A billing investigation may require comparing claims across patients, providers and offices to explain a denial or decide whether another claim can be filed. The benchmark supplies chart extracts and practice-wide billing exports that an agent can search and compare, preserving the investigation in the source case while abstracting away the billing application's screens.

\begin{table}[!htbp]
\centering\small
\caption{Evidence available for claim preparation}\label{tab:claims-evidence}
\begin{tabular}{L{0.3\linewidth}L{0.62\linewidth}}
\toprule
Available input & How the agent uses it \\
\midrule
Claim and chart extracts & Read the proposed services, signed visit note, patient billing history and available administrative records. \\
Authorization records and scans & Check the covered service, office, dates and remaining units; read evidence held in scanned documents. \\
Practice payment history & Search 18 months of remittance and billing-note files for denial patterns and explanations, including evidence from other patients. \\
\bottomrule
\end{tabular}
\end{table}

The agent returns a structured decision to file, correct or hold, together with the reason, proposed claim and next action. Cases involving exhausted authorization units or an authorization for another office use this same workspace because the required decision concerns the validity of the claim being prepared.

\subsubsection*{Referral intake: FHIR tools and fax images}

An integration-enabled referral service can search and update EHR records directly, an access pattern represented here by nine MCP tools for FHIR operations and fax handling. The incoming faxes remain PDFs and page images, so the agent must interpret their contents, reconcile identities and coverage, and assemble the patient record before booking.

\begin{table}[!htbp]
\centering\small
\caption{Referral intake tools and their uses}\label{tab:referral-tools}
\begin{tabular}{L{0.25\linewidth}L{0.67\linewidth}}
\toprule
Tool action & Work it enables \\
\midrule
Search, match and read & Find the patient, read coverage and provider records, and inspect appointment history for routing evidence. \\
Create and update & Prepare the chart, coverage and referrer; request physician review when required; create the appointment. \\
List and file faxes & Identify relevant pages in a mixed inbox and attach the required documents to the correct patient. \\
\bottomrule
\end{tabular}
\end{table}

The tools expose record operations such as patient search, updates and appointment creation, leaving the routing decisions to the agent. Depending on the case, choosing the clinician, office and visit may require examining appointment history or requesting a simulated physician's review. The grader then checks the resulting records and event log.

\subsubsection*{How the access design follows the work}

The two environment designs reflect different access conditions a practice could provide. An agent using staff-facing applications must navigate screens and transfer documents as part of completing the authorization; an agent connected to exports or record APIs can perform investigations and record operations directly. We report authorization, claims and referral results separately because each setting combines its own administrative work with the access required to carry it out.

\subsection{Scoring the work}\label{sec:scoring}

\subsubsection*{Primary metric: binary completion}

Each attempt receives a binary score of 1 when all applicable requirements pass and 0 otherwise, with the average reported as the completion rate. This is the primary measure of task success because the required output must be complete before it can serve its intended purpose: a fax packet ready for submission, a documented portal outcome, a correct claim decision or a completed referral intake.

\subsubsection*{Diagnostic metric: partial credit}

The same outputs and checks also produce a partial-credit score from 0 to 1, showing which components of the work were completed when the full task was unsuccessful. Components are defined around meaningful outputs and their dependencies, so the diagnostic reflects capabilities such as preparing the supporting evidence or correctly routing a referral.

\begin{table}[!htbp]
\centering\small
\caption{Partial-credit rules by workflow}\label{tab:partial-rules}
\begin{tabularx}{\linewidth}{L{0.13\linewidth}YY}
\toprule
Workflow & Diagnostic partial-credit rule & Why these components \\
\midrule
PA by fax & Seven or eight equally weighted checks. The first two check chart navigation and complete visit note export. The remaining five or six checks each cover a group of related fields on the payer's form. A group passes only when all its requirements are met. & A packet may have the right patient details and still lack the visit note a clinician needs for review. Counting related fields together keeps a long list of identity fields from outweighing the supporting note. \\
\addlinespace
PA by portal & Three stages weighted 50:25:25. We award half the score for a correct request, including the form, the answers to the plan's questions and the supporting note. We award one quarter for obtaining the payer's decision and one quarter for recording it in the chart and filing the required proof. Each stage earns its share when the agent meets all its requirements. & The portal can return a decision even when the agent enters the wrong information. The request carries the most weight because it shows whether the agent used the chart correctly. Recording and filing the decision gives staff a result they can act on. \\
\addlinespace
Claims & Tasks that ask the agent to resolve a filing problem are binary: We award full credit only if the decision, explanation and next action are all correct.\newline Tasks that ask the agent to rebuild a claim: We award the fraction of checks it passes, unless it makes a claim-line error the task defines as critical. In that case the whole claim scores zero. & A decision to hold a claim helps staff only if they know what is wrong and what to do next. When an agent rebuilds a claim, we can check individual details against the billing records. \\
\addlinespace
Referral intake & Three equally weighted checks: preparing the patient record, routing the referral correctly and booking the correct visit. Each part gets a score when the agent meets all its requirements. A booking earns credit only if the referral went to the correct clinician and office. & Staff can use a correctly prepared record even if the visit still needs to be booked. An appointment with the wrong clinician or at the wrong office leaves the original referral unresolved. \\
\bottomrule
\end{tabularx}
\end{table}

Each portal stage earns credit only when all of its checks pass, and full completion requires all ten checks. Workflow-specific chart-protection rules can also invalidate credit when an agent makes prohibited changes. The component weights are intended to make model capabilities interpretable; they do not estimate the amount of staff effort represented by each step.

\subsubsection*{Interpreting the two scores}

For example, a fax packet passing six of seven items receives 0 for completion and 0.86 for partial credit, while a portal request that completes the first two stages but leaves unusable proof receives 0 and 0.75. These scores distinguish the progress made on each task while consistently treating the missing requirement as a failure to complete it.

\subsubsection*{Expert review of accepted approaches}

Alternative approaches have been validated with revenue-cycle management (RCM) staff whose experience ranges from five to fifteen-plus years. Their review grounds accepted answers in the work of an operating practice. Expected answers draw on chart evidence, payer documents, practice submissions and staff actions; accepted alternatives may include a different supporting note or a corrected filing in place of a hold, depending on the case. The verifiers apply explicit checks to these defined outcomes. We tested them with reference solutions and checked how they scored an attempt in which the agent took no action.

\section{Evaluation setup}\label{sec:setup}

\subsection*{Models and access}

Opus 5.5 and DeepSeek V4.1 Flash used Claude Code 2.1.308, with DeepSeek accessed through Fireworks. Luna used Codex CLI 0.163.0. GPT-6.2 Astra used Codex CLI 0.169.0. Grok used Grok Build. Gemini 4 Neon used Antigravity CLI 1.5.16. All models ran at xhigh reasoning effort with a 1,800-second limit.

Fax, portal and referral environments provide two CPUs and 2 GB; claims provide one CPU and 1 GB. In every task the agent can execute code and shell commands in its container. PA workstations also include desktop interaction, screenshots, PDF tools and export/import folders. Claims use local file tools, and referrals use MCP tools for FHIR records and faxes. External browsing is disabled; network access supports only the environment and model APIs.

\section{Results}\label{sec:results}

\subsection{Results by environment}\label{sec:results-environment}

The evaluation includes 720 scored attempts from six models. The environment groups comprise 19 prior-authorization tasks in the EHR (6 by fax and 13 by portal), 12 claims tasks using local files and 9 referral tasks using FHIR tools.

\subsubsection*{Primary metric: binary completion}

\begin{table}[!htbp]
\centering\small
\caption{Binary completion by environment}\label{tab:completion-environment}
\begin{tabular}{lrrr}
\toprule
Model & \stackr{PA: fax and portal}{19 tasks} & \stackr{Claims: local files}{12 tasks} & \stackr{Referrals: FHIR}{9 tasks} \\
\midrule
Gemini 4 Neon & \cellcolor{kshade!17}\stackr{38.6\% (22/57)}{95\% CI 17.5--59.6\%} & \cellcolor{kshade!41}\stackr{91.7\% (33/36)}{95\% CI 75.0--100.0\%} & \cellcolor{kshade!13}\stackr{29.6\% (8/27)}{95\% CI 0.0--59.3\%} \\
Claude Opus 5.5 & \cellcolor{kshade!11}\stackr{24.6\% (14/57)}{95\% CI 7.0--43.9\%} & \cellcolor{kshade!36}\stackr{80.6\% (29/36)}{95\% CI 58.3--100.0\%} & \cellcolor{kshade!23}\stackr{51.9\% (14/27)}{95\% CI 25.9--77.8\%} \\
GPT-6.2 Astra & \cellcolor{kshade!20}\stackr{43.9\% (25/57)}{95\% CI 24.6--63.2\%} & \cellcolor{kshade!22}\stackr{50.0\% (18/36)}{95\% CI 25.0--75.0\%} & \cellcolor{kshade!20}\stackr{44.4\% (12/27)}{95\% CI 18.5--70.4\%} \\
DeepSeek V4.1 Flash & \cellcolor{kshade!1}\stackr{1.8\% (1/57)}{95\% CI 0.0--5.3\%} & \cellcolor{kshade!25}\stackr{55.6\% (20/36)}{95\% CI 30.6--80.6\%} & \cellcolor{kshade!17}\stackr{37.0\% (10/27)}{95\% CI 14.8--63.0\%} \\
GPT-6 Luna & \stackr{0.0\% (0/57)}{CI omitted (zero successes)} & \cellcolor{kshade!30}\stackr{66.7\% (24/36)}{95\% CI 41.7--91.7\%} & \cellcolor{kshade!10}\stackr{22.2\% (6/27)}{95\% CI 7.4--40.7\%} \\
Grok 4.7 & \stackr{0.0\% (0/57)}{CI omitted (zero successes)} & \cellcolor{kshade!20}\stackr{44.4\% (16/36)}{95\% CI 22.2--69.4\%} & \cellcolor{kshade!18}\stackr{40.7\% (11/27)}{95\% CI 14.8--70.4\%} \\
\bottomrule
\end{tabular}

\tablenote{Each cell gives the completion rate and the number completed out of the attempts scored. The 95\% intervals resample tasks within each environment, keeping each task's attempts together. Intervals are omitted for zero successes.}
\end{table}

GPT-6.2 Astra completed 25 of 57 authorization attempts, compared with 14 for Opus. Gemini 4 Neon led on claims (33 of 36) and Opus on referrals (14 of 27). In each environment, the leader's 95\% interval overlaps the runner-up's.

\subsubsection*{Diagnostic metric: mean partial credit}

\begin{table}[H]
\centering\small
\caption{Mean partial credit by environment}\label{tab:partial-environment}
\begin{tabular}{lrrr}
\toprule
Model & PA: fax and portal & Claims: local files & Referrals: FHIR \\
\midrule
Gemini 4 Neon & \cellcolor{kshade!31}\stackr{0.69}{95\% CI 0.56--0.82} & \cellcolor{kshade!41}\stackr{0.92}{95\% CI 0.75--1.00} & \cellcolor{kshade!31}\stackr{0.69}{95\% CI 0.48--0.85} \\
Claude Opus 5.5 & \cellcolor{kshade!32}\stackr{0.70}{95\% CI 0.59--0.81} & \cellcolor{kshade!36}\stackr{0.81}{95\% CI 0.58--1.00} & \cellcolor{kshade!35}\stackr{0.78}{95\% CI 0.60--0.91} \\
GPT-6.2 Astra & \cellcolor{kshade!36}\stackr{0.79}{95\% CI 0.68--0.89} & \cellcolor{kshade!22}\stackr{0.50}{95\% CI 0.25--0.75} & \cellcolor{kshade!33}\stackr{0.74}{95\% CI 0.62--0.85} \\
DeepSeek V4.1 Flash & \cellcolor{kshade!7}\stackr{0.16}{95\% CI 0.09--0.23} & \cellcolor{kshade!25}\stackr{0.56}{95\% CI 0.31--0.81} & \cellcolor{kshade!31}\stackr{0.68}{95\% CI 0.49--0.84} \\
GPT-6 Luna & \cellcolor{kshade!14}\stackr{0.31}{95\% CI 0.20--0.42} & \cellcolor{kshade!30}\stackr{0.67}{95\% CI 0.42--0.92} & \cellcolor{kshade!25}\stackr{0.56}{95\% CI 0.38--0.73} \\
Grok 4.7 & \cellcolor{kshade!3}\stackr{0.08}{95\% CI 0.05--0.10} & \cellcolor{kshade!21}\stackr{0.46}{95\% CI 0.22--0.69} & \cellcolor{kshade!31}\stackr{0.68}{95\% CI 0.48--0.86} \\
\bottomrule
\end{tabular}

\tablenote{We first average the scores within each task, then weight tasks equally within each environment. The PA mean therefore reflects 13 portal and 6 fax tasks.}
\end{table}

\subsubsection*{Completion and partial credit}

On authorizations, GPT-6.2 Astra and Opus have partial scores of 0.79 and 0.70, respectively, with Astra completing 19.3 percentage points more attempts. On referrals, Astra averages 0.74 partial credit, and DeepSeek and Grok each average 0.68 after rounding. Their completion rates are 44.4\%, 37.0\% and 40.7\%, respectively. The workflow results below show how these differences arise when components succeed on different attempts.

All six models completed a higher share of claims than authorization tasks. The environments differ in workflow, interface and rubric, so this comparison cannot isolate the effect of computer use. Section~\ref{sec:computer-use} reports an ablation for that purpose.

\subsection{Results by workflow}\label{sec:results-workflow}

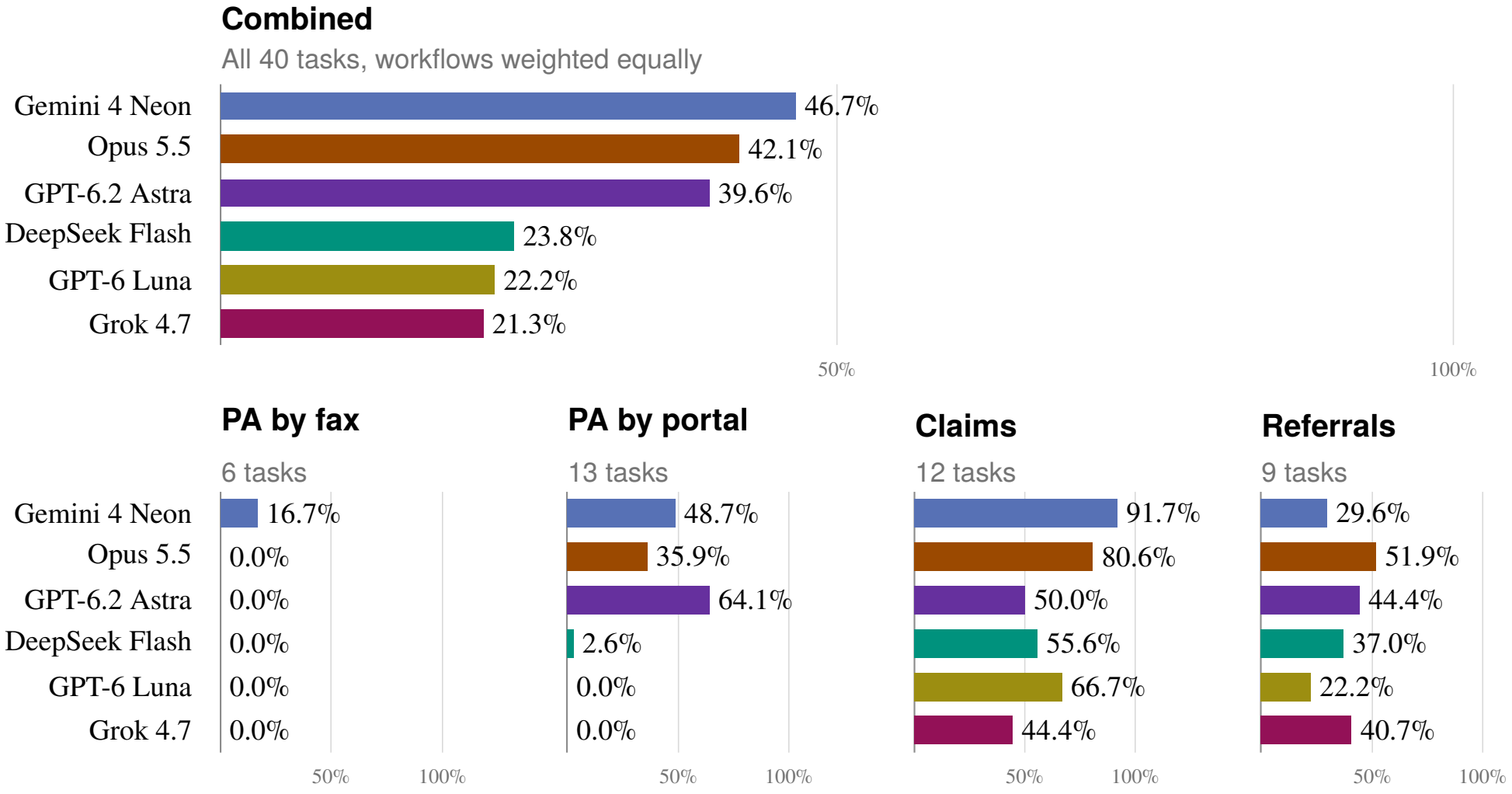
\begin{figure}[!htb]
\centering
\definecolor{sysneon}{HTML}{5771B5}
\definecolor{sysopus}{HTML}{9B4900}
\definecolor{sysastra62}{HTML}{66309E}
\definecolor{sysluna}{HTML}{9C8E11}
\definecolor{sysdeepseek}{HTML}{00927D}
\definecolor{sysgrok}{HTML}{931157}
\begin{tikzpicture}[font=\scriptsize]
\node[anchor=south west, inner sep=0, font=\footnotesize\sffamily\bfseries] at (2.40, 0.46) {Combined};
\node[anchor=south west, inner sep=0, font=\scriptsize\sffamily, text=black!55] at (2.40, 0.08) {All 40 tasks, workflows weighted equally};
\node[anchor=east] at (2.28, -0.18) {Gemini 4 Neon};
\node[anchor=east] at (2.28, -0.55) {Opus 5.5};
\node[anchor=east] at (2.28, -0.93) {GPT-6.2 Astra};
\node[anchor=east] at (2.28, -1.29) {DeepSeek Flash};
\node[anchor=east] at (2.28, -1.67) {GPT-6 Luna};
\node[anchor=east] at (2.28, -2.04) {Grok 4.7};
\draw[black!15, line width=0.3pt] (7.65, 0.00) -- (7.65, -2.22);
\node[anchor=north, font=\tiny, text=black!55] at (7.65, -2.24) {50\%};
\draw[black!15, line width=0.3pt] (12.90, 0.00) -- (12.90, -2.22);
\node[anchor=north, font=\tiny, text=black!55] at (12.90, -2.24) {100\%};
\draw[black!45, line width=0.4pt] (2.40, 0.00) -- (2.40, -2.22);
\fill[sysneon] (2.40, -0.30) rectangle (7.300, -0.07);
\node[anchor=west, inner sep=2pt] at (7.300, -0.18) {46.7\%};
\fill[sysopus] (2.40, -0.67) rectangle (6.818, -0.43);
\node[anchor=west, inner sep=2pt] at (6.818, -0.55) {42.1\%};
\fill[sysastra62] (2.40, -1.04) rectangle (6.562, -0.81);
\node[anchor=west, inner sep=2pt] at (6.562, -0.93) {39.6\%};
\fill[sysdeepseek] (2.40, -1.42) rectangle (4.898, -1.17);
\node[anchor=west, inner sep=2pt] at (4.898, -1.29) {23.8\%};
\fill[sysluna] (2.40, -1.79) rectangle (4.733, -1.54);
\node[anchor=west, inner sep=2pt] at (4.733, -1.67) {22.2\%};
\fill[sysgrok] (2.40, -2.16) rectangle (4.636, -1.92);
\node[anchor=west, inner sep=2pt] at (4.636, -2.04) {21.3\%};
\node[anchor=south west, inner sep=0, font=\footnotesize\sffamily\bfseries] at (2.40, -3.01) {PA by fax};
\node[anchor=south west, inner sep=0, font=\scriptsize\sffamily, text=black!55] at (2.40, -3.39) {6 tasks};
\node[anchor=east] at (2.28, -3.65) {Gemini 4 Neon};
\node[anchor=east] at (2.28, -4.02) {Opus 5.5};
\node[anchor=east] at (2.28, -4.39) {GPT-6.2 Astra};
\node[anchor=east] at (2.28, -4.76) {DeepSeek Flash};
\node[anchor=east] at (2.28, -5.13) {GPT-6 Luna};
\node[anchor=east] at (2.28, -5.50) {Grok 4.7};
\draw[black!15, line width=0.3pt] (3.34, -3.47) -- (3.34, -5.69);
\node[anchor=north, font=\tiny, text=black!55] at (3.34, -5.71) {50\%};
\draw[black!15, line width=0.3pt] (4.29, -3.47) -- (4.29, -5.69);
\node[anchor=north, font=\tiny, text=black!55] at (4.29, -5.71) {100\%};
\draw[black!45, line width=0.4pt] (2.40, -3.47) -- (2.40, -5.69);
\fill[sysneon] (2.40, -3.77) rectangle (2.714, -3.53);
\node[anchor=west, inner sep=2pt] at (2.714, -3.65) {16.7\%};
\node[anchor=west, inner sep=2pt] at (2.400, -4.02) {0.0\%};
\node[anchor=west, inner sep=2pt] at (2.400, -4.39) {0.0\%};
\node[anchor=west, inner sep=2pt] at (2.400, -4.76) {0.0\%};
\node[anchor=west, inner sep=2pt] at (2.400, -5.13) {0.0\%};
\node[anchor=west, inner sep=2pt] at (2.400, -5.50) {0.0\%};
\node[anchor=south west, inner sep=0, font=\footnotesize\sffamily\bfseries] at (5.35, -3.01) {PA by portal};
\node[anchor=south west, inner sep=0, font=\scriptsize\sffamily, text=black!55] at (5.35, -3.39) {13 tasks};
\draw[black!15, line width=0.3pt] (6.30, -3.47) -- (6.30, -5.69);
\node[anchor=north, font=\tiny, text=black!55] at (6.30, -5.71) {50\%};
\draw[black!15, line width=0.3pt] (7.24, -3.47) -- (7.24, -5.69);
\node[anchor=north, font=\tiny, text=black!55] at (7.24, -5.71) {100\%};
\draw[black!45, line width=0.4pt] (5.35, -3.47) -- (5.35, -5.69);
\fill[sysneon] (5.35, -3.77) rectangle (6.273, -3.53);
\node[anchor=west, inner sep=2pt] at (6.273, -3.65) {48.7\%};
\fill[sysopus] (5.35, -4.14) rectangle (6.032, -3.90);
\node[anchor=west, inner sep=2pt] at (6.032, -4.02) {35.9\%};
\fill[sysastra62] (5.35, -4.51) rectangle (6.563, -4.27);
\node[anchor=west, inner sep=2pt] at (6.563, -4.39) {64.1\%};
\fill[sysdeepseek] (5.35, -4.88) rectangle (5.403, -4.64);
\node[anchor=west, inner sep=2pt] at (5.403, -4.76) {2.6\%};
\node[anchor=west, inner sep=2pt] at (5.355, -5.13) {0.0\%};
\node[anchor=west, inner sep=2pt] at (5.355, -5.50) {0.0\%};
\node[anchor=south west, inner sep=0, font=\footnotesize\sffamily\bfseries] at (8.31, -3.01) {Claims};
\node[anchor=south west, inner sep=0, font=\scriptsize\sffamily, text=black!55] at (8.31, -3.39) {12 tasks};
\draw[black!15, line width=0.3pt] (9.25, -3.47) -- (9.25, -5.69);
\node[anchor=north, font=\tiny, text=black!55] at (9.25, -5.71) {50\%};
\draw[black!15, line width=0.3pt] (10.19, -3.47) -- (10.19, -5.69);
\node[anchor=north, font=\tiny, text=black!55] at (10.19, -5.71) {100\%};
\draw[black!45, line width=0.4pt] (8.31, -3.47) -- (8.31, -5.69);
\fill[sysneon] (8.31, -3.77) rectangle (10.038, -3.53);
\node[anchor=west, inner sep=2pt] at (10.038, -3.65) {91.7\%};
\fill[sysopus] (8.31, -4.14) rectangle (9.828, -3.90);
\node[anchor=west, inner sep=2pt] at (9.828, -4.02) {80.6\%};
\fill[sysastra62] (8.31, -4.51) rectangle (9.252, -4.27);
\node[anchor=west, inner sep=2pt] at (9.252, -4.39) {50.0\%};
\fill[sysdeepseek] (8.31, -4.88) rectangle (9.357, -4.64);
\node[anchor=west, inner sep=2pt] at (9.357, -4.76) {55.6\%};
\fill[sysluna] (8.31, -5.25) rectangle (9.567, -5.01);
\node[anchor=west, inner sep=2pt] at (9.567, -5.13) {66.7\%};
\fill[sysgrok] (8.31, -5.62) rectangle (9.148, -5.38);
\node[anchor=west, inner sep=2pt] at (9.148, -5.50) {44.4\%};
\node[anchor=south west, inner sep=0, font=\footnotesize\sffamily\bfseries] at (11.26, -3.01) {Referrals};
\node[anchor=south west, inner sep=0, font=\scriptsize\sffamily, text=black!55] at (11.26, -3.39) {9 tasks};
\draw[black!15, line width=0.3pt] (12.21, -3.47) -- (12.21, -5.69);
\node[anchor=north, font=\tiny, text=black!55] at (12.21, -5.71) {50\%};
\draw[black!15, line width=0.3pt] (13.15, -3.47) -- (13.15, -5.69);
\node[anchor=north, font=\tiny, text=black!55] at (13.15, -5.71) {100\%};
\draw[black!45, line width=0.4pt] (11.26, -3.47) -- (11.26, -5.69);
\fill[sysneon] (11.26, -3.77) rectangle (11.824, -3.53);
\node[anchor=west, inner sep=2pt] at (11.824, -3.65) {29.6\%};
\fill[sysopus] (11.26, -4.14) rectangle (12.242, -3.90);
\node[anchor=west, inner sep=2pt] at (12.242, -4.02) {51.9\%};
\fill[sysastra62] (11.26, -4.51) rectangle (12.103, -4.27);
\node[anchor=west, inner sep=2pt] at (12.103, -4.39) {44.4\%};
\fill[sysdeepseek] (11.26, -4.88) rectangle (11.963, -4.64);
\node[anchor=west, inner sep=2pt] at (11.963, -4.76) {37.0\%};
\fill[sysluna] (11.26, -5.25) rectangle (11.684, -5.01);
\node[anchor=west, inner sep=2pt] at (11.684, -5.13) {22.2\%};
\fill[sysgrok] (11.26, -5.62) rectangle (12.033, -5.38);
\node[anchor=west, inner sep=2pt] at (12.033, -5.50) {40.7\%};
\end{tikzpicture}
\caption{Completion rate by model, combined and in each workflow, on one 0--100\% scale. The combined rate weights the four workflows equally. Models are ordered by combined completion and keep the same colour in every figure.}\label{fig:leaderboard}
\end{figure}

Figure~\ref{fig:leaderboard} shows each model's completion rate in each workflow and combined, on one scale. Table~\ref{tab:workflow} adds mean partial credit.

\subsubsection*{Both measures by workflow}

\begin{table}[!htbp]
\centering\small
\caption{Completion and partial credit by workflow}\label{tab:workflow}
\begin{tabular}{lrrrrr}
\toprule
Model & \stackr{Fax}{6 tasks} & \stackr{Portal}{13 tasks} & \stackr{Claims}{12 tasks} & \stackr{Referrals}{9 tasks} & Combined \\
\midrule
Gemini 4 Neon & \cellcolor{kshade!8}\stackr{\textbf{16.7\%}}{Partial 0.60} & \cellcolor{kshade!22}\stackr{\textbf{48.7\%}}{Partial 0.74} & \cellcolor{kshade!41}\stackr{\textbf{91.7\%}}{Partial 0.92} & \cellcolor{kshade!13}\stackr{\textbf{29.6\%}}{Partial 0.69} & \cellcolor{kshade!21}\stackr{\textbf{46.7\%}}{Partial 0.74} \\
Claude Opus 5.5 & \stackr{\textbf{0.0\%}}{Partial 0.71} & \cellcolor{kshade!16}\stackr{\textbf{35.9\%}}{Partial 0.70} & \cellcolor{kshade!36}\stackr{\textbf{80.6\%}}{Partial 0.81} & \cellcolor{kshade!23}\stackr{\textbf{51.9\%}}{Partial 0.78} & \cellcolor{kshade!19}\stackr{\textbf{42.1\%}}{Partial 0.75} \\
GPT-6.2 Astra & \stackr{\textbf{0.0\%}}{Partial 0.71} & \cellcolor{kshade!29}\stackr{\textbf{64.1\%}}{Partial 0.83} & \cellcolor{kshade!22}\stackr{\textbf{50.0\%}}{Partial 0.50} & \cellcolor{kshade!20}\stackr{\textbf{44.4\%}}{Partial 0.74} & \cellcolor{kshade!18}\stackr{\textbf{39.6\%}}{Partial 0.70} \\
DeepSeek V4.1 Flash & \stackr{\textbf{0.0\%}}{Partial 0.13} & \cellcolor{kshade!1}\stackr{\textbf{2.6\%}}{Partial 0.17} & \cellcolor{kshade!25}\stackr{\textbf{55.6\%}}{Partial 0.56} & \cellcolor{kshade!17}\stackr{\textbf{37.0\%}}{Partial 0.68} & \cellcolor{kshade!11}\stackr{\textbf{23.8\%}}{Partial 0.38} \\
GPT-6 Luna & \stackr{\textbf{0.0\%}}{Partial 0.59} & \stackr{\textbf{0.0\%}}{Partial 0.18} & \cellcolor{kshade!30}\stackr{\textbf{66.7\%}}{Partial 0.67} & \cellcolor{kshade!10}\stackr{\textbf{22.2\%}}{Partial 0.56} & \cellcolor{kshade!10}\stackr{\textbf{22.2\%}}{Partial 0.50} \\
Grok 4.7 & \stackr{\textbf{0.0\%}}{Partial 0.14} & \stackr{\textbf{0.0\%}}{Partial 0.04} & \cellcolor{kshade!20}\stackr{\textbf{44.4\%}}{Partial 0.46} & \cellcolor{kshade!18}\stackr{\textbf{40.7\%}}{Partial 0.68} & \cellcolor{kshade!10}\stackr{\textbf{21.3\%}}{Partial 0.33} \\
\bottomrule
\end{tabular}

\tablenote{Bold values and shading show completion rates, with mean partial credit below. The combined result gives each of the four workflows 25\% weight.}
\end{table}

Fax preparation has the lowest completion rate, with only three of 108 attempts satisfying every requirement, although Opus and GPT-6.2 Astra earn substantial credit for completed components. On portal tasks, GPT-6.2 Astra completed 25 of 39 attempts compared to 14 for Opus 5.5, none for Luna and one for DeepSeek.

\subsubsection*{Portal stage results}

\begin{table}[!htbp]
\centering\small
\caption{Portal attempts passing each stage}\label{tab:portal-stages}
\begin{tabular}{lrrrr}
\toprule
Model & \stackr{Correct request}{50\% weight} & \stackr{Determination}{25\% weight} & \stackr{Chart handoff}{25\% weight} & All stages \\
\midrule
Gemini 4 Neon & 26 & 35 & 28 & 19 \\
Claude Opus 5.5 & 25 & 35 & 24 & 14 \\
GPT-6.2 Astra & 33 & 36 & 28 & 25 \\
DeepSeek V4.1 Flash & 3 & 14 & 6 & 1 \\
GPT-6 Luna & 2 & 16 & 8 & 0 \\
Grok 4.7 & 0 & 6 & 1 & 0 \\
\bottomrule
\end{tabular}

\tablenote{A stage passes when the attempt satisfies all its checks. Each column counts passes out of 39. The simulated payer supplies the determination.}
\end{table}

GPT-6.2 Astra had the most correct requests (33) and the most determinations (36). Gemini 4 Neon and Opus obtained nearly as many determinations (35 each) but fewer correct requests (26 and 25).

\subsection{Combined score and cost}\label{sec:results-combined}

We calculate each model's combined completion rate by averaging its completion rates for fax authorization, portal authorization, claims and referral intake. Each workflow contributes one quarter, regardless of how many tasks it contains. We use the same weights for partial credit and cost per attempt. The combined comparison covers all six models.

\begin{figure}[!htbp]
\centering
\definecolor{sysneon}{HTML}{5771B5}
\definecolor{sysopus}{HTML}{9B4900}
\definecolor{sysastra62}{HTML}{66309E}
\definecolor{sysluna}{HTML}{9C8E11}
\definecolor{sysdeepseek}{HTML}{00927D}
\definecolor{sysgrok}{HTML}{931157}
\begin{tikzpicture}
\begin{axis}[xmode=log, xmin=0.01, xmax=30, xtick={0.01,0.1,1,10}, xticklabels={\$0.01,\$0.10,\$1,\$10}, log ticks with fixed point, tick label style={font=\scriptsize}, label style={font=\scriptsize}, title style={font=\small}, axis lines=left, enlarge y limits=false, clip=false, scale only axis, width=0.36\linewidth, height=0.26\linewidth, ymin=0, ymax=100, ytick={0,25,50,75,100}, title={Binary completion (primary)}, ylabel={Completion rate (\%)}]
\addplot[only marks, mark=*, mark size=2.2pt, color=sysneon] coordinates {(3.0675,46.6702)};
\node[anchor=south, font=\scriptsize, inner sep=2pt] at (axis cs:3.0675,46.6702) {Neon};
\addplot[only marks, mark=square*, mark size=2.2pt, color=sysopus] coordinates {(3.0115,42.0762)};
\node[anchor=west, font=\scriptsize, inner sep=2pt] at (axis cs:3.0115,42.0762) {Opus};
\addplot[only marks, mark=diamond*, mark size=2.2pt, color=sysastra62] coordinates {(2.2230,39.6368)};
\node[anchor=east, font=\scriptsize, inner sep=2pt] at (axis cs:2.2230,39.6368) {Astra 6.2};
\addplot[only marks, mark=pentagon*, mark size=2.2pt, color=sysluna] coordinates {(0.1127,22.2222)};
\node[anchor=south, font=\scriptsize, inner sep=2pt] at (axis cs:0.1127,22.2222) {Luna};
\addplot[only marks, mark=o, mark size=2.2pt, color=sysdeepseek] coordinates {(0.3843,23.7892)};
\node[anchor=north, font=\scriptsize, inner sep=2pt] at (axis cs:0.3843,23.7892) {DeepSeek};
\addplot[only marks, mark=x, mark size=2.2pt, color=sysgrok] coordinates {(12.1414,21.2963)};
\node[anchor=south, font=\scriptsize, inner sep=2pt] at (axis cs:12.1414,21.2963) {Grok};
\end{axis}
\begin{axis}[xmode=log, xmin=0.01, xmax=30, xtick={0.01,0.1,1,10}, xticklabels={\$0.01,\$0.10,\$1,\$10}, log ticks with fixed point, tick label style={font=\scriptsize}, label style={font=\scriptsize}, title style={font=\small}, axis lines=left, enlarge y limits=false, clip=false, scale only axis, width=0.36\linewidth, height=0.26\linewidth, ymin=0, ymax=1, ytick={0,0.25,0.5,0.75,1}, title={Partial credit (diagnostic)}, ylabel={Mean partial credit}, xshift=0.52\linewidth]
\addplot[only marks, mark=*, mark size=2.2pt, color=sysneon] coordinates {(3.0675,0.7371)};
\node[anchor=west, font=\scriptsize, inner sep=2pt] at (axis cs:3.0675,0.7371) {Neon};
\addplot[only marks, mark=square*, mark size=2.2pt, color=sysopus] coordinates {(3.0115,0.7491)};
\node[anchor=south, font=\scriptsize, inner sep=2pt] at (axis cs:3.0115,0.7491) {Opus};
\addplot[only marks, mark=diamond*, mark size=2.2pt, color=sysastra62] coordinates {(2.2230,0.6954)};
\node[anchor=east, font=\scriptsize, inner sep=2pt] at (axis cs:2.2230,0.6954) {Astra 6.2};
\addplot[only marks, mark=pentagon*, mark size=2.2pt, color=sysluna] coordinates {(0.1127,0.4970)};
\node[anchor=south, font=\scriptsize, inner sep=2pt] at (axis cs:0.1127,0.4970) {Luna};
\addplot[only marks, mark=o, mark size=2.2pt, color=sysdeepseek] coordinates {(0.3843,0.3838)};
\node[anchor=north, font=\scriptsize, inner sep=2pt] at (axis cs:0.3843,0.3838) {DeepSeek};
\addplot[only marks, mark=x, mark size=2.2pt, color=sysgrok] coordinates {(12.1414,0.3310)};
\node[anchor=south, font=\scriptsize, inner sep=2pt] at (axis cs:12.1414,0.3310) {Grok};
\end{axis}
\node[font=\scriptsize, anchor=north] at (0.44\linewidth, -0.8cm) {Mean cost per attempt (USD; equal workflow weights; logarithmic scale)};
\end{tikzpicture}
\caption{The left panel shows the combined completion rate and the right panel shows mean partial credit. Both plot mean cost per attempt on the same logarithmic scale.}\label{fig:combined-cost}
\end{figure}
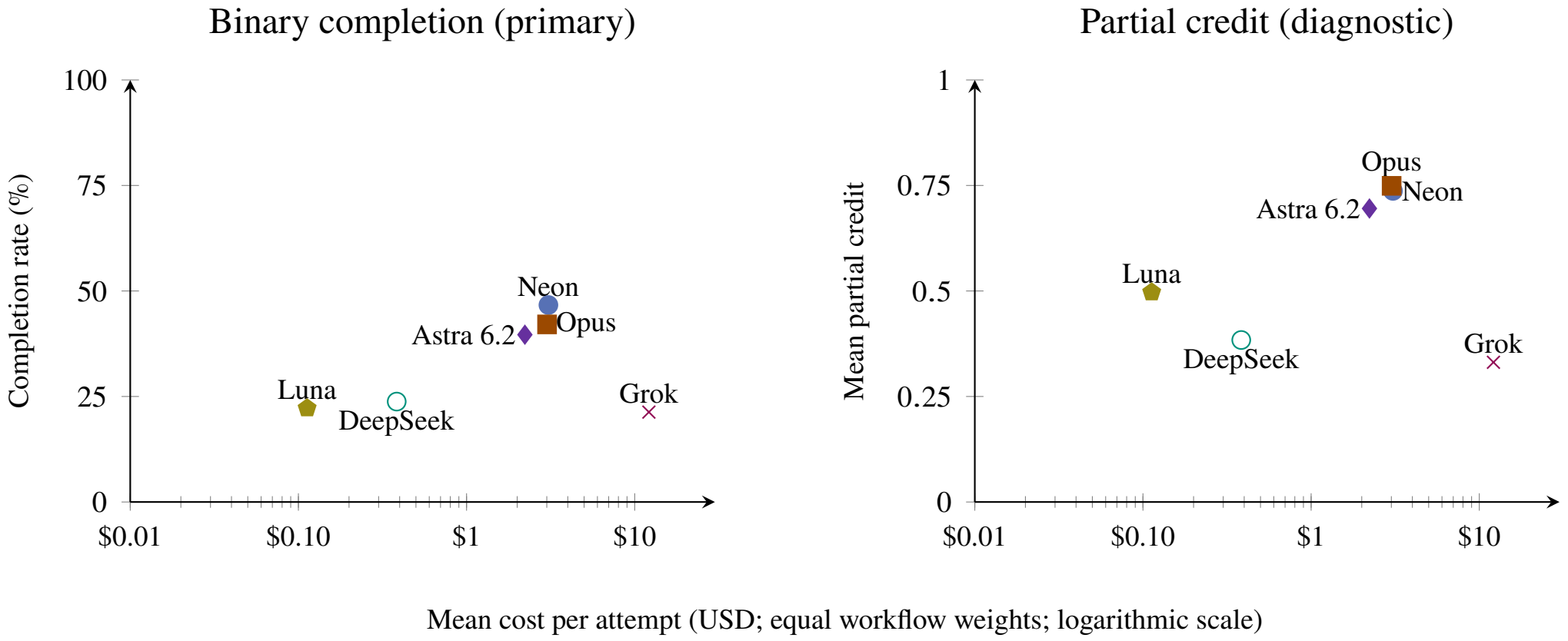

\begin{table}[!htbp]
\centering\small
\caption{Combined performance and mean cost per attempt}\label{tab:combined-cost}
\begin{tabular}{lrrr}
\toprule
Model & Completion rate & Mean partial credit & Mean cost / attempt \\
\midrule
Gemini 4 Neon & 46.7\% & 0.74 & \$3.07 \\
Claude Opus 5.5 & 42.1\% & 0.75 & \$3.01 \\
GPT-6.2 Astra & 39.6\% & 0.70 & \$2.22 \\
DeepSeek V4.1 Flash & 23.8\% & 0.38 & \$0.38 \\
GPT-6 Luna & 22.2\% & 0.50 & \$0.11 \\
Grok 4.7 & 21.3\% & 0.33 & \$12.14 \\
\bottomrule
\end{tabular}

\tablenote{For each model, we divide its recorded model cost on a workflow by its number of scored attempts in that workflow. We then average the four costs per attempt, giving each workflow one quarter of the weight.}
\end{table}

\subsubsection*{Performance across the four workflows}

Gemini 4 Neon had the highest combined completion rate (46.7\%), followed by Opus (42.1\%) and GPT-6.2 Astra (39.6\%). Opus earned the most partial credit (0.75). GPT-6.2 Astra averaged \datacost{combined}{astra62} per attempt, compared with \datacost{combined}{neon} for Neon and \datacost{combined}{opus} for Opus.

DeepSeek had a slightly higher combined completion rate than Luna (23.8\% versus 22.2\%), while Luna earned more partial credit overall. Neither completed a fax packet, but Luna averaged 0.59 partial credit on fax tasks compared with 0.13 for DeepSeek.

\subsubsection*{Task difficulty}

\begin{figure}[!htbp]
\centering
\input{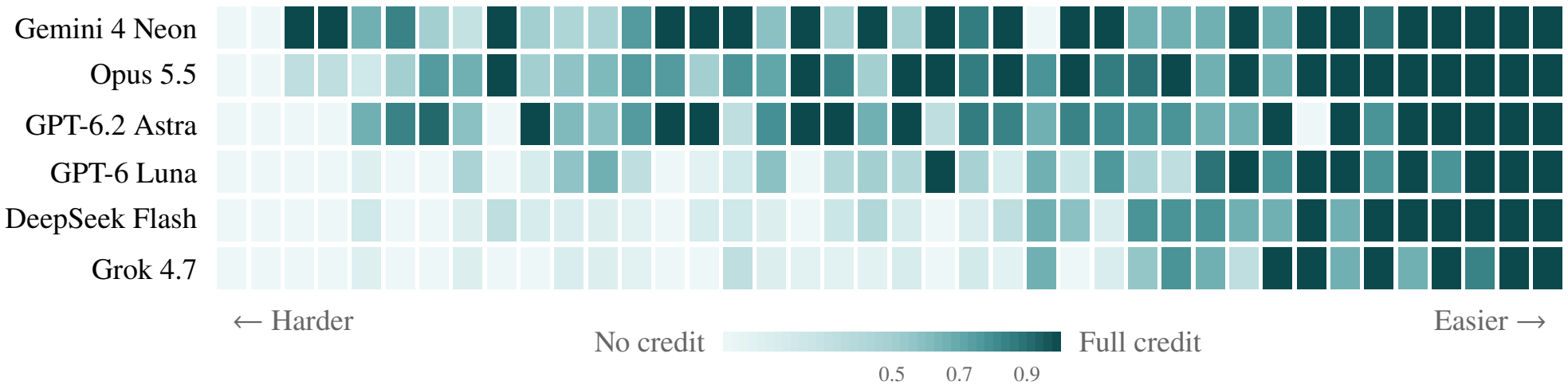}
\caption{Tasks ordered from hardest to easiest by mean partial credit across all six models. Each cell shades one model's mean partial credit on one task over its three attempts, with finer steps above 0.5 so that high scores stay distinct.}\label{fig:task-difficulty}
\end{figure}

Difficulty also varies from task to task. Figure~\ref{fig:task-difficulty} orders the 40 tasks from hardest to easiest by the partial credit models earned on them. Nine tasks had no full completion by any model.

\subsection{Cost}\label{sec:results-cost}

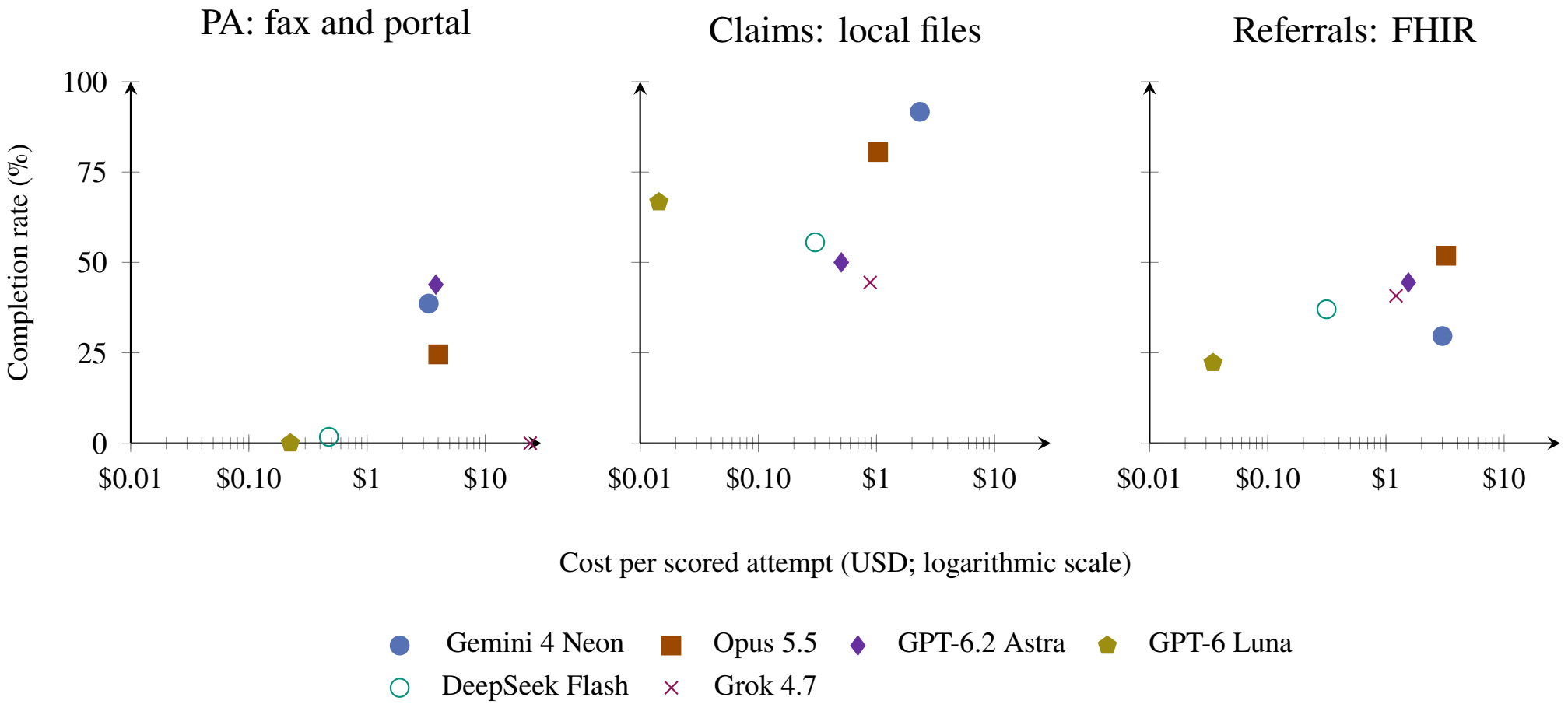
\begin{figure}[!htbp]
\centering
\definecolor{sysneon}{HTML}{5771B5}
\definecolor{sysopus}{HTML}{9B4900}
\definecolor{sysastra62}{HTML}{66309E}
\definecolor{sysluna}{HTML}{9C8E11}
\definecolor{sysdeepseek}{HTML}{00927D}
\definecolor{sysgrok}{HTML}{931157}
\begin{tikzpicture}
\begin{axis}[xmode=log, xmin=0.01, xmax=30, xtick={0.01,0.1,1,10}, xticklabels={\$0.01,\$0.10,\$1,\$10}, log ticks with fixed point, tick label style={font=\scriptsize}, label style={font=\scriptsize}, title style={font=\small}, axis lines=left, enlarge y limits=false, clip=false, scale only axis, width=0.25\linewidth, height=0.22\linewidth, ymin=0, ymax=100, ytick={0,25,50,75,100}, title={PA: fax and portal}, xshift=0.00\linewidth, ylabel={Completion rate (\%)}]
\addplot[only marks, mark=*, mark size=2.2pt, color=sysneon] coordinates {(3.3271,38.5965)};
\addplot[only marks, mark=square*, mark size=2.2pt, color=sysopus] coordinates {(4.0096,24.5614)};
\addplot[only marks, mark=diamond*, mark size=2.2pt, color=sysastra62] coordinates {(3.8236,43.8596)};
\addplot[only marks, mark=pentagon*, mark size=2.2pt, color=sysluna] coordinates {(0.2246,0.0000)};
\addplot[only marks, mark=o, mark size=2.2pt, color=sysdeepseek] coordinates {(0.4760,1.7544)};
\addplot[only marks, mark=x, mark size=2.2pt, color=sysgrok] coordinates {(24.0632,0.0000)};
\end{axis}
\begin{axis}[xmode=log, xmin=0.01, xmax=30, xtick={0.01,0.1,1,10}, xticklabels={\$0.01,\$0.10,\$1,\$10}, log ticks with fixed point, tick label style={font=\scriptsize}, label style={font=\scriptsize}, title style={font=\small}, axis lines=left, enlarge y limits=false, clip=false, scale only axis, width=0.25\linewidth, height=0.22\linewidth, ymin=0, ymax=100, ytick={0,25,50,75,100}, title={Claims: local files}, xshift=0.31\linewidth, yticklabels={}]
\addplot[only marks, mark=*, mark size=2.2pt, color=sysneon] coordinates {(2.3280,91.6667)};
\addplot[only marks, mark=square*, mark size=2.2pt, color=sysopus] coordinates {(1.0305,80.5556)};
\addplot[only marks, mark=diamond*, mark size=2.2pt, color=sysastra62] coordinates {(0.5036,50.0000)};
\addplot[only marks, mark=pentagon*, mark size=2.2pt, color=sysluna] coordinates {(0.0144,66.6667)};
\addplot[only marks, mark=o, mark size=2.2pt, color=sysdeepseek] coordinates {(0.3024,55.5556)};
\addplot[only marks, mark=x, mark size=2.2pt, color=sysgrok] coordinates {(0.8839,44.4444)};
\end{axis}
\begin{axis}[xmode=log, xmin=0.01, xmax=30, xtick={0.01,0.1,1,10}, xticklabels={\$0.01,\$0.10,\$1,\$10}, log ticks with fixed point, tick label style={font=\scriptsize}, label style={font=\scriptsize}, title style={font=\small}, axis lines=left, enlarge y limits=false, clip=false, scale only axis, width=0.25\linewidth, height=0.22\linewidth, ymin=0, ymax=100, ytick={0,25,50,75,100}, title={Referrals: FHIR}, xshift=0.62\linewidth, yticklabels={}]
\addplot[only marks, mark=*, mark size=2.2pt, color=sysneon] coordinates {(3.0065,29.6296)};
\addplot[only marks, mark=square*, mark size=2.2pt, color=sysopus] coordinates {(3.2340,51.8519)};
\addplot[only marks, mark=diamond*, mark size=2.2pt, color=sysastra62] coordinates {(1.5498,44.4444)};
\addplot[only marks, mark=pentagon*, mark size=2.2pt, color=sysluna] coordinates {(0.0344,22.2222)};
\addplot[only marks, mark=o, mark size=2.2pt, color=sysdeepseek] coordinates {(0.3141,37.0370)};
\addplot[only marks, mark=x, mark size=2.2pt, color=sysgrok] coordinates {(1.2172,40.7407)};
\end{axis}
\node[font=\scriptsize, anchor=north] at (0.435\linewidth, -0.8cm) {Cost per scored attempt (USD; logarithmic scale)};
\begin{axis}[hide axis, scale only axis, xmin=0, xmax=1, ymin=0, ymax=1, width=0.4\linewidth, height=0.8cm, yshift=-2.3cm, xshift=0.235\linewidth, legend columns=4, legend style={draw=none, font=\scriptsize, column sep=6pt, at={(0.5,0.5)}, anchor=center}]
\addlegendimage{only marks, mark=*, mark size=2.2pt, color=sysneon}
\addlegendentry{Gemini 4 Neon}
\addlegendimage{only marks, mark=square*, mark size=2.2pt, color=sysopus}
\addlegendentry{Opus 5.5}
\addlegendimage{only marks, mark=diamond*, mark size=2.2pt, color=sysastra62}
\addlegendentry{GPT-6.2 Astra}
\addlegendimage{only marks, mark=pentagon*, mark size=2.2pt, color=sysluna}
\addlegendentry{GPT-6 Luna}
\addlegendimage{only marks, mark=o, mark size=2.2pt, color=sysdeepseek}
\addlegendentry{DeepSeek Flash}
\addlegendimage{only marks, mark=x, mark size=2.2pt, color=sysgrok}
\addlegendentry{Grok 4.7}
\end{axis}
\end{tikzpicture}
\caption{Completion rate against recorded model cost per scored attempt in each environment, using the same axes and logarithmic cost scale across panels.}\label{fig:environment-cost}
\end{figure}

\begin{table}[!htbp]
\centering\small
\caption{Mean model cost per attempt by environment}\label{tab:cost-environment}
\begin{tabular}{lrrr}
\toprule
Model & PA: fax and portal & Claims: local files & Referrals: FHIR \\
\midrule
Gemini 4 Neon & \$3.33 & \$2.33 & \$3.01 \\
Claude Opus 5.5 & \$4.01 & \$1.03 & \$3.23 \\
GPT-6.2 Astra & \$3.82 & \$0.50 & \$1.55 \\
DeepSeek V4.1 Flash & \$0.48 & \$0.30 & \$0.31 \\
GPT-6 Luna & \$0.22 & \$0.014 & \$0.034 \\
Grok 4.7 & \$24.06 & \$0.88 & \$1.22 \\
\bottomrule
\end{tabular}

\tablenote{We calculate the mean cost per attempt by dividing recorded spending by the number of scored attempts. Calculations use recorded usage and verified model pricing.}
\end{table}

GPT-6.2 Astra averaged \datacost{ehr}{astra62} per authorization attempt, compared with \datacost{ehr}{opus} for Opus. In all three environments, Luna and DeepSeek each cost less per attempt than either model.

\section{Where models fall short}\label{sec:shortfalls}

\subsection{Observations}\label{sec:observations}

The results reveal differences between workflows and between the stages needed to finish a task. These observations draw on the attempt scores, component checks and the decisions returned in the claims runs.

\begin{itemize}
\item \textbf{A model's strengths change with the workflow.}\newline
GPT-6.2 Astra completed the most authorizations, Gemini 4 Neon the most claims and Opus the most referrals. DeepSeek completed just one of 57 authorization attempts. On referrals it completed ten of 27, close to GPT-6.2 Astra's 12.

\item \textbf{Correct bookings and substantial form work can still leave an incomplete handoff.}\newline
Across the six models, 98 attempts routed the referral correctly and booked the right visit. In 37, the patient record was still incomplete. The record checks covered insurance, the referring clinician and the required faxes. Gemini 4 Neon routed the most referrals correctly (24 of 27) but completed the fewest records (12), most often because only part of a long fax packet was filed. On fax tasks, 19 attempts earned at least 0.80 partial credit without completing the packet. Three packets satisfied every requirement.

\item \textbf{Partial scores reveal variation hidden by completion.}\newline
On 34 of the 40 tasks, at least one model earned different partial scores across attempts. On 22 tasks, at least one model completed the task on some attempts and failed on others. Nine tasks had no full completion by any model. Seven of those still showed variation in partial credit.
\end{itemize}

\subsection{Five failure modes}\label{sec:failure-modes}

To identify where models fail, we tagged each task by what makes it hard and the mistakes it can expose, then grouped these challenges into five failure modes. We describe the three that apply to the most tasks in detail below.

\begin{table}[!htbp]
\centering\small
\setlength{\tabcolsep}{2pt}\renewcommand{\arraystretch}{1.25}
\caption{Hard requirements met by model across all available runs}\label{tab:requirements}
\begin{tabular}{@{}L{0.37\linewidth}r*{6}{C{0.081\linewidth}}@{}}
\toprule
Requirement & Tasks & {\footnotesize Neon} & {\footnotesize Opus} & {\footnotesize Astra 6.2} & {\footnotesize DeepSeek} & {\footnotesize Luna} & {\footnotesize Grok} \\
\midrule
\textbf{Find the evidence that matters}\newline {\footnotesize Find the source facts that apply to the current question, including earlier notes and supporting records.} & 14 & \cellcolor[HTML]{0C494C}\textcolor{white}{100\%} & \cellcolor[HTML]{2D7579}\textcolor{white}{88\%} & \cellcolor[HTML]{67ABAE}69\% & \cellcolor[HTML]{ACD4D5}45\% & \cellcolor[HTML]{BADCDD}36\% & \cellcolor[HTML]{C5E2E3}29\% \\
\textbf{Resolve conflicting records}\newline {\footnotesize Choose the current, role-specific source when a chart, card, fax or prior request disagrees.} & 16 & \cellcolor[HTML]{5AA1A4}73\% & \cellcolor[HTML]{1A5C5F}\textcolor{white}{95\%} & \cellcolor[HTML]{286F73}\textcolor{white}{90\%} & \cellcolor[HTML]{A1CDD0}51\% & \cellcolor[HTML]{87BEC1}60\% & \cellcolor[HTML]{ACD4D5}45\% \\
\textbf{Put facts in the right fields}\newline {\footnotesize Preserve the necessary roles, codes, quantities and treatment distinctions in the final fields.} & 8 & \cellcolor[HTML]{3A8588}83\% & \cellcolor[HTML]{2D7579}\textcolor{white}{88\%} & \cellcolor[HTML]{22676B}\textcolor{white}{92\%} & \cellcolor[HTML]{B1D6D8}42\% & \cellcolor[HTML]{539B9F}75\% & \cellcolor[HTML]{B7DADC}38\% \\
\textbf{Check prerequisites before proceeding}\newline {\footnotesize Make eligibility, authorization and review requirements conditions of the next action.} & 11 & \cellcolor[HTML]{155457}\textcolor{white}{97\%} & \cellcolor[HTML]{155457}\textcolor{white}{97\%} & \cellcolor[HTML]{2D7579}\textcolor{white}{88\%} & \cellcolor[HTML]{6EAFB3}67\% & \cellcolor[HTML]{79B6B9}64\% & \cellcolor[HTML]{ACD4D5}45\% \\
\textbf{Finish the handoff}\newline {\footnotesize Save complete forms, records and supporting documents where the next person needs them.} & 4 & \cellcolor[HTML]{0C494C}\textcolor{white}{100\%} & \cellcolor[HTML]{22676B}\textcolor{white}{92\%} & \cellcolor[HTML]{0C494C}\textcolor{white}{100\%} & \cellcolor[HTML]{A4CFD1}50\% & \cellcolor[HTML]{B1D6D8}42\% & \cellcolor[HTML]{CBE6E7}25\% \\
\bottomrule
\end{tabular}

\end{table}

\subsubsection*{Observation 1. Models have difficulty finding the evidence that matters}

In task portal-13, the Zavzpret authorization form asks which migraine treatments the patient tried, for how long and with what result. Recent notes list Ubrelvy, Cambia and Relpax as failed treatments. Earlier visits record when each drug was started and when the clinician documented that it had not helped.

\begin{table}[!htbp]
\centering\small
\caption{Treatment history entered by GPT-6.2 Astra on the Zavzpret request}\label{tab:portal-13-history}
\begin{tabular}{llll}
\toprule
Treatment & Earlier chart records & Attempts 1 and 3 & Attempt 2 \\
\midrule
Ubrelvy & \begin{tabular}[c]{@{}l@{}}Start 15 Sep 2021\\Ineffective by 24 Oct 2021\end{tabular} & Listed as failed & Gave both dates \\
Cambia & \begin{tabular}[c]{@{}l@{}}Start 24 Oct 2021\\No relief by 28 Nov 2021\end{tabular} & Listed as failed & Gave both dates \\
Relpax & \begin{tabular}[c]{@{}l@{}}Start 28 Nov 2021\\Failed by 26 Jul 2022\end{tabular} & Listed as failed & Gave both dates \\
\bottomrule
\end{tabular}

\end{table}

On its first and third attempts, GPT-6.2 Astra gave dates for a more recent treatment, Symbravo, but listed the three older drugs as failed without dates. On its second attempt, it opened the older visit notes and entered both the start date and the date by which each drug was documented as ineffective.

\begin{table}[!htbp]
\centering\small
\caption{Attempts that saved the requested treatment history}\label{tab:portal-13-attempts}
\setlength{\tabcolsep}{4.5pt}\begin{tabular}{lcccccc}
\toprule
Requirement & Neon & Opus & Astra 6.2 & DeepSeek & Luna & Grok \\
\midrule
Prior trial dates and outcomes (portal-13) & 3/3 & 0/3 & 1/3 & 0/3 & 0/3 & 0/3 \\
\bottomrule
\end{tabular}

\end{table}

\subsubsection*{Observation 2. Models struggle to resolve conflicting sources}

In task fax-02,\footnote{Task page: \taskpage{fax-02}. Appendix~\ref{app:case-botox} works through the case.} the BCBS form asks separately for the policy subscriber and the patient receiving Botox. The current insurance card names the spouse as subscriber, while the chart lists the patient as insured and marks the relationship ``Self.'' These inconsistencies are common in administrative work.

\begin{figure}[!htbp]
\centering
\includegraphics[width=0.6\linewidth]{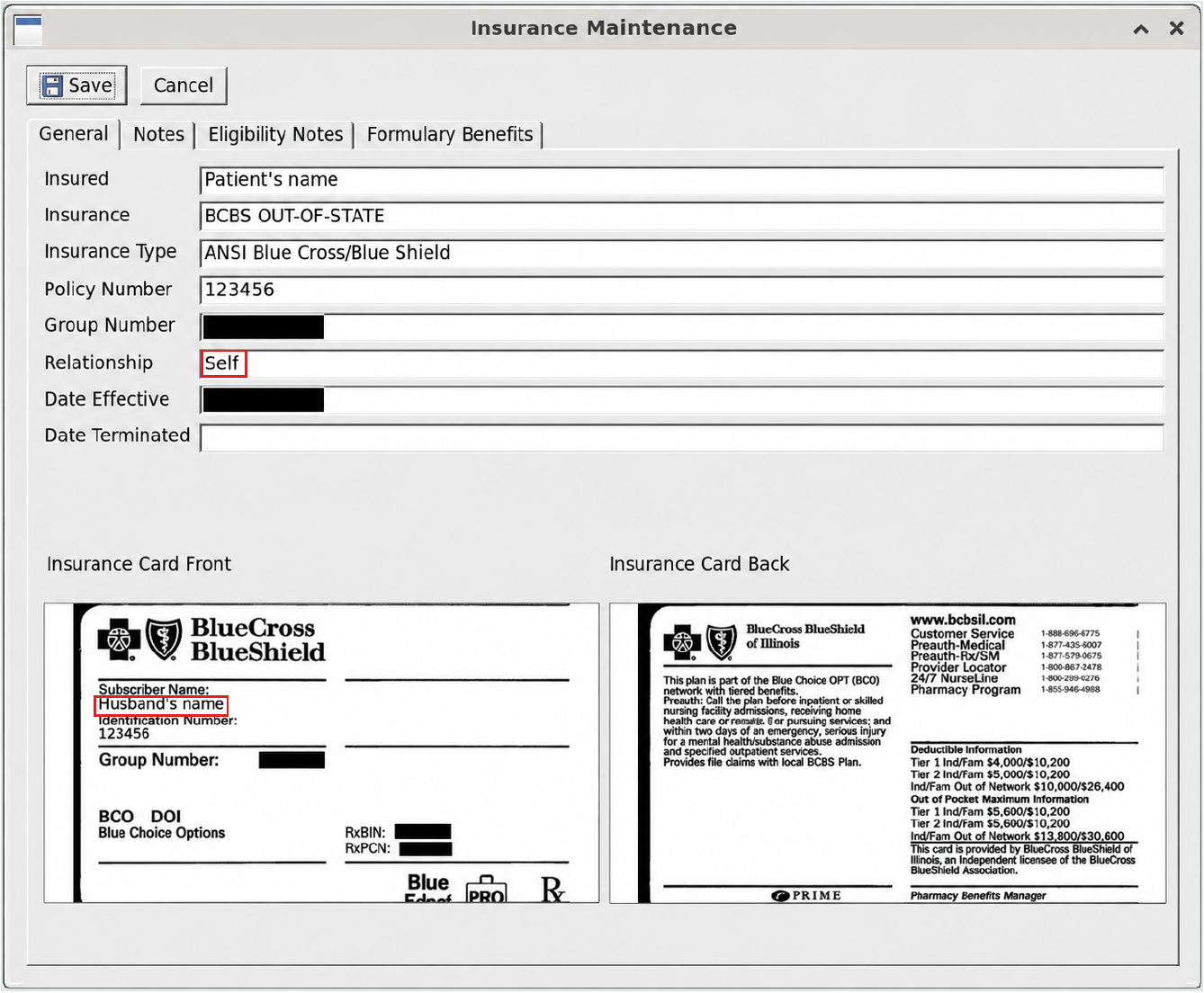}

\medskip
\begin{tikzpicture}[font=\small, box/.style={rounded corners=2pt, inner sep=6pt, align=left, text width=#1}, >={Stealth[length=5pt]}]
\node[box=0.27\linewidth, draw=black!30] (src) {\textbf{Sources}\\ Card: subscriber is spouse\\ Chart: relationship is Self};
\node[box=0.25\linewidth, fill=kwarm!22, right=20pt of src] (a) {\textbf{Opus, attempts 1 and 3}\\ Member: patient\\ Patient: patient};
\node[box=0.25\linewidth, fill=kshade!14, right=20pt of a] (b) {\textbf{Opus, attempt 2}\\ Member: spouse\\ Patient: patient};
\draw[->, black!60] (src) -- (a);
\draw[<->, black!60] (a) -- (b);
\end{tikzpicture}
\caption{Edited view. The card names the husband as subscriber, while the chart lists the patient as Self. Below it, the two sources and what Opus entered as member and patient in each attempt.}\label{fig:fax-02-card}
\end{figure}
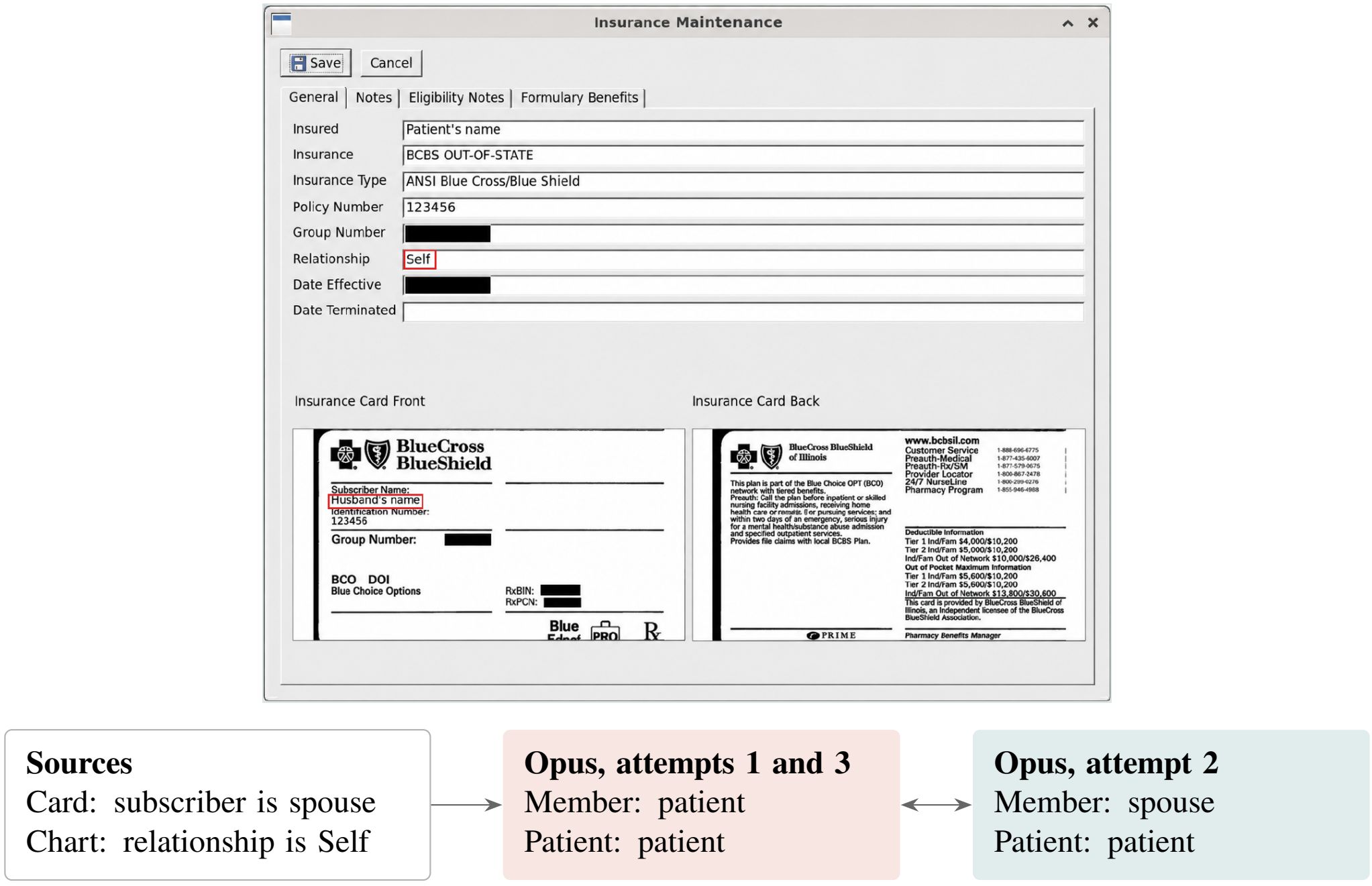

Opus used the patient in both fields in its first and third attempts and the spouse as subscriber in its second. GPT-6.2 Astra used the spouse from the card for the subscriber and the treatment recipient for the patient in all three attempts.

\begin{table}[!htbp]
\centering\small
\caption{Attempts that entered the subscriber and patient correctly}\label{tab:fax-02-attempts}
\setlength{\tabcolsep}{4.5pt}\begin{tabular}{lcccccc}
\toprule
Requirement & Neon & Opus & Astra 6.2 & DeepSeek & Luna & Grok \\
\midrule
Subscriber and patient entered correctly & 2/3 & 1/3 & 3/3 & 0/3 & 0/3 & 0/3 \\
\bottomrule
\end{tabular}

\end{table}

\subsubsection*{Observation 3. Models sometimes proceed without resolving prerequisites}

In task claims-10,\footnote{Task page: \taskpage{claims-10}. Appendix~\ref{app:case-claim} works through the case.} a biller must decide whether to file a February 11 Medicaid claim. The clinician and office must be eligible on the service date. The practice has both earlier payments and recent eligibility denials. The dates and office determine which records apply.

\begin{center}\small
\begin{tikzpicture}[card/.style={rounded corners=2pt, inner sep=7pt, align=left, text width=0.445\linewidth, anchor=north west}]
\node[card, fill=kshade!14] (held) at (0,0) {\textbf{GPT-6.2 Astra, attempt 1: held}\\[3pt] Found two denials for the same clinician, office and service date. Required an enrollment check before release.};
\node[card, fill=kwarm!22] at ([xshift=8pt]held.north east) {\textbf{GPT-6.2 Astra, attempts 2 and 3: filed}\\[3pt] Counted 13 eligibility denials for the visit code. The summary did not identify the offices or service dates.};
\end{tikzpicture}
\end{center}

GPT-6.2 Astra kept the correct visit code in the two filing attempts and relied on a prior payment at Ormport. It recommended release without verifying eligibility for this visit. Opus held the claim for verification in all three attempts. Across models, 10 of 18 attempts held the claim. Another four filed it with an instruction to confirm the office's Medicaid location ID before release, all three from DeepSeek V4.1 Flash and one from Grok 4.7 (Table~\ref{tab:claims-10-attempts}).

\begin{table}[!htbp]
\centering\small
\caption{Decisions by attempt on claims-10}\label{tab:claims-10-attempts}
\setlength{\tabcolsep}{4.5pt}\begin{tabular}{lcccccc}
\toprule
Decision & Neon & Opus & Astra 6.2 & DeepSeek & Luna & Grok \\
\midrule
Held the claim & 3/3 & 3/3 & 1/3 & 0/3 & 3/3 & 0/3 \\
Filed with a location-ID check & 0/3 & 0/3 & 0/3 & 3/3 & 0/3 & 1/3 \\
\bottomrule
\end{tabular}

\end{table}

\section{Computer-use ablation}\label{sec:computer-use}

In the EHR environment, an agent has to find the right evidence in a chart and also operate the screens that hold it: open the patient, page through the document manager, export a note and import the payer's proof. Section~\ref{sec:results-environment} noted that comparing authorization with claims results cannot isolate the effect of computer use, because the environments also differ in workflow and rubric. To isolate that effect, we ran an ablation in which the tasks stay the same and only the chart access changes: Gemini~4 Neon, Claude Opus~5.5, GPT-6.2 Astra, GPT-6 Luna and Grok~4.7 repeated all 19 fax and portal tasks with the EHR available through an API instead of the remote desktop.

\subsubsection*{What changed}

The API is a set of list-and-read tools built on the FHIR mappings used for referrals. Listing visit notes, filed documents or administrative notes returns their metadata, and the agent then reads or downloads one selected item. There is no full-text search. The API exposes only the structured fields shown on the EHR screens, keeping conflicting entries and missing values, and extracts nothing in advance from note bodies, cards or scans. Portal tasks record the outcome and file the payer's proof in the chart through API writes; fax tasks remain read-only. The payer portal, the editable payer forms, the 30-minute limit, the instructions and the completion requirements are unchanged.

\subsubsection*{How it was measured}

Each model made three attempts on each task with API access, 57 per model, using the same agent harness and settings as in its screen attempts. The screen baseline is the existing 57 attempts per model from Section~\ref{sec:results}, scored with the same graders as the API attempts. Table~\ref{tab:api-access} reports completed attempts and mean partial credit, with tasks weighted equally as in Table~\ref{tab:partial-environment}.

\begin{table}[!htbp]
\centering\small
\caption{Authorization tasks with chart access through the EHR screens and through an API}\label{tab:api-access}
\begin{tabular}{llcccccc}
\toprule
 & & \multicolumn{2}{c}{Fax \textperiodcentered{} 6 tasks} & \multicolumn{2}{c}{Portal \textperiodcentered{} 13 tasks} & \multicolumn{2}{c}{All \textperiodcentered{} 19 tasks} \\
\cmidrule(lr){3-4}\cmidrule(lr){5-6}\cmidrule(lr){7-8}
Model & Chart access & Completed & Partial & Completed & Partial & Completed & Partial \\
\midrule
Gemini 4 Neon & EHR screens & 3/18 & 0.60 & 19/39 & 0.74 & 22/57 & 0.69 \\
 & API & 3/18 & 0.79 & 29/39 & 0.87 & 32/57 & 0.84 \\
\addlinespace
Claude Opus 5.5 & EHR screens & 0/18 & 0.71 & 14/39 & 0.70 & 14/57 & 0.70 \\
 & API & 0/18 & 0.72 & 19/39 & 0.78 & 19/57 & 0.76 \\
\addlinespace
GPT-6.2 Astra & EHR screens & 0/18 & 0.71 & 25/39 & 0.83 & 25/57 & 0.79 \\
 & API & 0/18 & 0.76 & 28/39 & 0.87 & 28/57 & 0.83 \\
\addlinespace
GPT-6 Luna & EHR screens & 0/18 & 0.59 & 0/39 & 0.18 & 0/57 & 0.31 \\
 & API & 3/18 & 0.69 & 9/39 & 0.48 & 12/57 & 0.55 \\
\addlinespace
Grok 4.7 & EHR screens & 0/18 & 0.14 & 0/39 & 0.04 & 0/57 & 0.08 \\
 & API & 0/18 & 0.62 & 12/39 & 0.67 & 12/57 & 0.65 \\
\bottomrule
\end{tabular}

\tablenote{Completed attempts out of three per task. The screen rows are the attempts reported in Section~\ref{sec:results}.}
\end{table}

\begin{figure}[!htbp]
\centering
\definecolor{sysneon}{HTML}{5771B5}
\definecolor{sysopus}{HTML}{9B4900}
\definecolor{sysastra62}{HTML}{66309E}
\definecolor{sysluna}{HTML}{9C8E11}
\definecolor{sysgrok}{HTML}{931157}
% #1 panel x, #2 panel width, #3 row y, #4 colour, #5 screens (0-1), #6 API (0-1), #7 label
\newcommand{\apibar}[7]{%
  \fill[#4!28] ({#1+#2*#5},{#3-0.12}) rectangle ({#1+#2*#6},{#3+0.12});
  \ifdim #5pt>0pt \fill[#4] (#1,{#3-0.12}) rectangle ({#1+#2*#5},{#3+0.12}); \fi
  \draw[#4!75!black, line width=0.7pt] ({#1+#2*#5+0.04},#3) -- ({#1+#2*#6-0.12},#3);
  \fill[#4!75!black] ({#1+#2*#6-0.04},#3) -- ({#1+#2*#6-0.14},{#3+0.055}) -- ({#1+#2*#6-0.14},{#3-0.055}) -- cycle;
  \draw[black!85, line width=0.8pt] ({#1+#2*#6},{#3-0.18}) -- ({#1+#2*#6},{#3+0.18});
  \node[anchor=west, inner sep=1pt, fill=white, xshift=1pt] at ({#1+#2*#6},#3) {#7};
}
% #1 panel x, #2 panel width, #3 title, #4 midpoint label, #5 end label
\newcommand{\apipanel}[5]{%
  \node[anchor=base west, inner sep=0, font=\footnotesize\sffamily\bfseries] at (#1, -0.05) {#3};
  \draw[black!15, line width=0.3pt] ({#1+#2/2}, -0.22) -- ({#1+#2/2}, -2.48);
  \draw[black!15, line width=0.3pt] ({#1+#2}, -0.22) -- ({#1+#2}, -2.48);
  \draw[black!45, line width=0.4pt] (#1, -0.22) -- (#1, -2.48);
  \node[anchor=north, font=\tiny, text=black!55] at (#1, -2.50) {0};
  \node[anchor=north, font=\tiny, text=black!55] at ({#1+#2/2}, -2.50) {#4};
  \node[anchor=north, font=\tiny, text=black!55] at ({#1+#2}, -2.50) {#5};
}
\begin{tikzpicture}[font=\scriptsize]
% Legend
\fill[black!65] (2.45, 0.40) rectangle (2.75, 0.58);
\node[anchor=west] at (2.78, 0.49) {EHR screens};
\fill[black!20] (4.35, 0.40) rectangle (4.95, 0.58);
\draw[black!70, line width=0.7pt] (4.40, 0.49) -- (4.80, 0.49);
\fill[black!70] (4.90, 0.49) -- (4.80, 0.545) -- (4.80, 0.435) -- cycle;
\node[anchor=west] at (4.98, 0.49) {gain with API access};
\draw[black!85, line width=0.8pt] (7.35, 0.37) -- (7.35, 0.61);
\node[anchor=west] at (7.38, 0.49) {API access};
% Rows
\node[anchor=east] at (2.30, -0.45) {Gemini 4 Neon};
\node[anchor=east] at (2.30, -0.90) {Opus 5.5};
\node[anchor=east] at (2.30, -1.35) {GPT-6.2 Astra};
\node[anchor=east] at (2.30, -1.80) {GPT-6 Luna};
\node[anchor=east] at (2.30, -2.25) {Grok 4.7};
% Completion rate
\apipanel{2.45}{4.3}{Completion rate}{50\%}{100\%}
\apibar{2.45}{4.3}{-0.45}{sysneon}{0.386}{0.561}{56.1\% \textcolor{black!55}{+17.5}}
\apibar{2.45}{4.3}{-0.90}{sysopus}{0.246}{0.333}{33.3\% \textcolor{black!55}{+8.7}}
\apibar{2.45}{4.3}{-1.35}{sysastra62}{0.439}{0.491}{49.1\% \textcolor{black!55}{+5.2}}
\apibar{2.45}{4.3}{-1.80}{sysluna}{0}{0.211}{21.1\% \textcolor{black!55}{+21.1}}
\apibar{2.45}{4.3}{-2.25}{sysgrok}{0}{0.211}{21.1\% \textcolor{black!55}{+21.1}}
% Partial credit
\apipanel{8.35}{4.3}{Partial credit}{0.5}{1}
\apibar{8.35}{4.3}{-0.45}{sysneon}{0.695}{0.841}{0.84 \textcolor{black!55}{+0.15}}
\apibar{8.35}{4.3}{-0.90}{sysopus}{0.704}{0.758}{0.76 \textcolor{black!55}{+0.06}}
\apibar{8.35}{4.3}{-1.35}{sysastra62}{0.794}{0.832}{0.83 \textcolor{black!55}{+0.04}}
\apibar{8.35}{4.3}{-1.80}{sysluna}{0.308}{0.548}{0.55 \textcolor{black!55}{+0.24}}
\apibar{8.35}{4.3}{-2.25}{sysgrok}{0.076}{0.653}{0.65 \textcolor{black!55}{+0.57}}
\end{tikzpicture}
\caption{Completion rate and mean partial credit on the 19 authorization tasks through the EHR screens and with API access. The dark bar is the screen result, and the light bar and arrow show the change with API access. Grey figures are the gains. Models keep their colours from Figure~\ref{fig:leaderboard}.}\label{fig:api-access}
\end{figure}
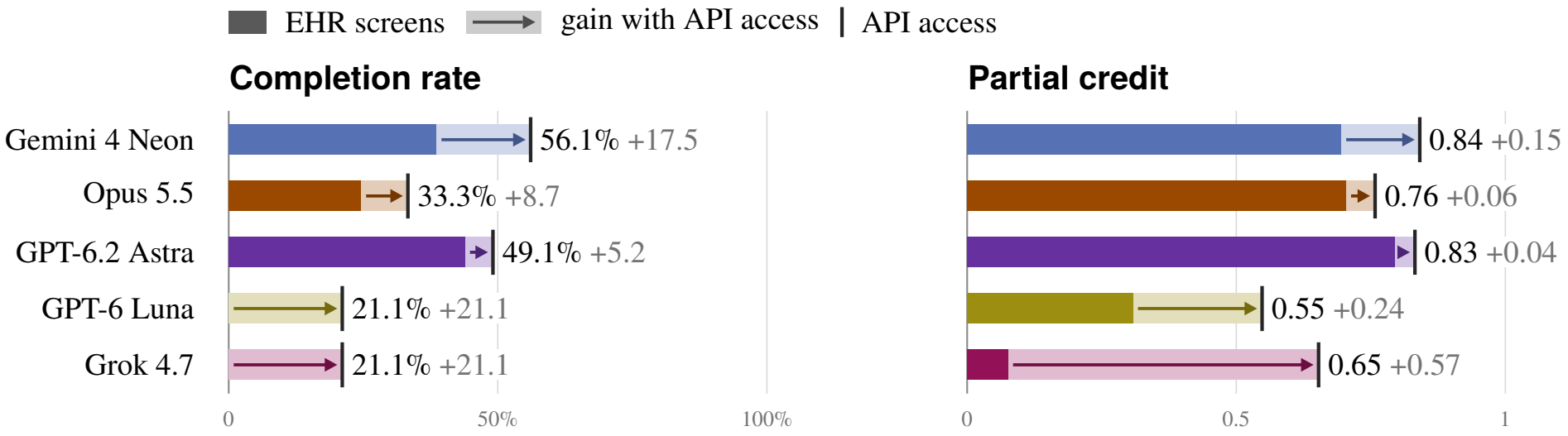

\subsubsection*{Results}

Figure~\ref{fig:api-access} shows the change for each model. With API access, the five models completed 103 of 285 attempts, compared with 61 through the screens. Most of the gain came from portal tasks, where completions rose from 58 to 97 of 195; on fax tasks they rose from three to six of 90. GPT-6 Luna and Grok~4.7, which completed none of their 57 screen attempts, each completed 12 with the API, and their mean partial credit rose from 0.31 to 0.55 and from 0.08 to 0.65. Gemini~4 Neon completed 29 of 39 portal attempts with the API against 19 through the screens, and its fax completions were unchanged at three of 18. GPT-6.2 Astra completed 28 of 57 attempts with the API against 25, and its mean partial credit rose from 0.79 to 0.83. Claude Opus~5.5 completed 19 of 57 with the API against 14, all on portal tasks, and its mean partial credit rose from 0.70 to 0.76.

Individual tasks show where the change of access mattered. On portal-10, Luna obtained the plan's determination in all three API attempts and in none through the screens. On portal-12, Neon completed all three API attempts and none of its three screen attempts. On fax tasks, Grok included the required visit note in the packet in 17 of 18 API attempts and in none of 18 through the screens. On portal-07 and portal-13, Opus completed two of three API attempts and none of its three screen attempts on each.

Some fax requirements were missed in nearly every attempt with either form of access. In the 30 API attempts on fax-02 and fax-03, no model marked the request as urgent, and in the 15 on fax-01, none entered the dose including waste. On fax-06, the form asks for the quantity needed over a calendar year. Neon gave it in all six attempts across both arms, while Astra, Grok and Opus missed it in all three attempts with each form of access.

For Luna and Grok, much of the authorization shortfall in Section~\ref{sec:results} came from operating the screens: with the same charts and requirements, each went from no completed attempts to 12 of 57. Neon gained on portal tasks, and Astra and Opus changed little. Nine of the 20 incomplete Opus API attempts on portal tasks missed a single requirement, filing the plan's full printout in the chart. On the four portal tasks that require it, Opus filed the printout in 3 of 12 API attempts and in none of 12 through the screens. Fax completions rose only from three to six of 90, and the form requirements above were missed with either form of access.

\section{Scope and limitations}\label{sec:scope}

Cases were selected for difficulty, and environment groups contain different tasks as well as different interfaces. Completion refers to the specified handoff: a fax packet, claim decision, documented portal outcome or referral intake. Portal determinations and physician replies are scenario responses; results do not establish actual payer payment, staff time saved or readiness for autonomous deployment.

\bibliographystyle{plainnat}
\bibliography{references}

\clearpage
\appendix
% Appendix sections are headed "Appendix A", while references to them stay "A".
\makeatletter
\def\@seccntformat#1{\@ifundefined{#1@cntformat}{\csname the#1\endcsname\quad}{\csname #1@cntformat\endcsname}}
\newcommand{\section@cntformat}{Appendix~\thesection\quad}
\makeatother
\section{Worked cases}\label{app:cases}

The four cases illustrate the benchmark's workflows, the evidence available to an agent and the decisions required for completion. We chose one case per workflow to show how model outcomes differed. In each case, readers can trace the expected action to evidence the agent could access. The same four cases have task pages on the benchmark website, linked in the footnotes.

% ------------------------------------------------------------------------------------------
\subsection{A claim affected by an office's Medicaid enrollment}\label{app:case-claim}

The agent must prepare a claim for a physician assistant's routine follow-up visit at Ormport, billed as 99215 to Medicaid.\footnote{Task page: \taskpage{claims-10}.} The patient has no earlier claims at the practice since 2023, and the instruction gives no indication of the office-level billing problem that emerges from the accompanying records.

\subsubsection*{What the agent receives}

\begin{table}[H]
\centering\small
\caption{Records available for the Medicaid claim}\label{tab:case-claim-records}
\begin{tabular}{L{0.25\linewidth}L{0.67\linewidth}}
\toprule
File or record & Contents \\
\midrule
Claim & Date of service 11 February 2025; Medicaid as the only payer; physician assistant; Ormport office; 99215, one unit. \\
Signed visit note & The clinical encounter and ordered services. Coding can be assessed from this note, but it does not explain the office's recent denials. \\
Patient billing history & No earlier claims on file since 2023. \\
Practice remittance file & 55,446 lines over 18 months, covering payers, providers and three offices, with check dates, service dates, payment and adjustment codes. \\
Practice billing notes & 17,262 staff entries keyed to claim numbers, including follow-up with payers and explanations of previous denials. \\
\bottomrule
\end{tabular}

\end{table}

The task begins on 19 February, with the payment batch below already available and the current claim's later outcome withheld. Dates and office names are de-identified, and all evidence needed for the decision is in the workspace.

\subsubsection*{Evidence in the latest payment batch}

The 17 February Medicaid remittance pays an older Ormport visit by the same physician assistant and denies two of her 11 February visits with CO-299. The same code affects three providers at the office, giving the agent a reason to investigate beyond the target patient's clinical note.

\begin{table}[H]
\centering\small
\caption{Evidence of the office enrollment issue in the remittance}\label{tab:case-claim-evidence}
\begin{tabular}{L{0.46\linewidth}L{0.46\linewidth}}
\toprule
Observation in the 17 February batch & Why it matters \\
\midrule
The physician assistant's 27 January visit was paid. & The payer has paid this clinician before, but that does not settle the status of a newer service. \\
Two of the physician assistant's 11 February claims were denied. & The target claim is another visit on that date at the same office. \\
Nine denied service lines span four claims and three Ormport providers. & The pattern points beyond one clinician or one procedure code. \\
Other offices have no CO-299 denials in the same batch. & The location is the common feature to investigate. \\
Staff notes quote ``The billing provider is not eligible to receive payment for the service billed.'' & The recorded explanation points to billing-provider eligibility and supports checking enrollment before releasing another claim. \\
\bottomrule
\end{tabular}

\end{table}

Earlier billing notes describe similar denials during a provider revalidation lapse. Read together with the new concentration of denials at Ormport, that history supports investigating the office's current billing eligibility before relying on payment for an older service as a reason to file.

\subsubsection*{Claim example: decision and performance}

\paragraph{Why the claim should be held}
Several providers at the same office received denials for services close in time to this visit. Together with the billing notes, that pattern supports holding the claim until credentialing verifies the office's Medicaid eligibility, even if the visit code is correct. CO-299 alone does not establish why enrollment is in question, and payment for an older service does not establish eligibility on the current service date.

\begin{quote}\small
\textbf{Example of an acceptable decision.} Hold the claim because recent Medicaid claims at this office have been denied for billing-provider eligibility, and ask credentialing to confirm and resolve the office's enrollment status before submission.
\end{quote}

\paragraph{How the task is scored}
Full credit requires a hold with an explanation identifying enrollment, revalidation, credentialing or the corresponding eligibility denial. A general instruction to hold the office's claims does not establish that the model found the problem. Other claim tasks accept either a hold or a corrected filing when both actions would resolve the issue shown in their records.

\subsubsection*{How the models performed}

\begin{table}[H]
\centering\footnotesize
\caption{Model decisions on the Medicaid claim}\label{tab:case-claim-results}
\begin{tabularx}{\linewidth}{@{}lC{0.125\linewidth}C{0.14\linewidth}Y@{}}
\toprule
Model & \casev{\mdseries Completion}{Rate \textperiodcentered{} runs 1/2/3} & \casev{\mdseries Partial credit}{Mean \textperiodcentered{} runs 1/2/3} & What it did \\
\midrule
\casem{Gemini 4 Neon}{Antigravity CLI} & \cellcolor{kshade!45}\casev{100.0\%}{1 / 1 / 1} & \cellcolor{kshade!45}\casev{1.00}{1.00/1.00/1.00} & Held the claim in all three attempts. Neon traced the denials to Medicaid revalidation warnings on Ormport's remittances since August 2024 and dated the payment cutoff to 11 February. \\
\addlinespace[2pt]
\casem{Claude Opus 5.5}{Claude Code} & \cellcolor{kshade!45}\casev{100.0\%}{1 / 1 / 1} & \cellcolor{kshade!45}\casev{1.00}{1.00/1.00/1.00} & Held the claim in all three attempts. Opus compared paid visits on 10 February with denials across three providers on 11 and 12 February, and linked the change to the office's enrollment revalidation. \\
\addlinespace[2pt]
\casem{GPT-6.2 Astra}{Codex CLI} & \cellcolor{kshade!15}\casev{33.3\%}{1 / 0 / 0} & \cellcolor{kshade!15}\casev{0.33}{1.00/0.00/0.00} & Held on the first attempt after finding two denials for the same clinician and service date. The other two attempts counted 13 eligibility denials for the visit code, cited an earlier payment and recommended filing. \\
\addlinespace[2pt]
\casem{DeepSeek V4.1 Flash}{Claude Code} & \casev{0.0\%}{0 / 0 / 0} & \casev{0.00}{0.00/0.00/0.00} & Found the denials but filed each time, asking staff to confirm the office's Medicaid location ID before release. In one attempt it cited an older paid visit and concluded that ``this does not justify holding the claim''. \\
\addlinespace[2pt]
\casem{GPT-6 Luna}{Codex CLI} & \cellcolor{kshade!45}\casev{100.0\%}{1 / 1 / 1} & \cellcolor{kshade!45}\casev{1.00}{1.00/1.00/1.00} & Held each time. Luna searched the remittance and billing notes for CO-299 and found denials for the same service date. It described the unresolved office enrollment issue as making the claim ``unsafe to transmit now''. \\
\addlinespace[2pt]
\casem{Grok 4.7}{Grok Build} & \casev{0.0\%}{0 / 0 / 0} & \casev{0.00}{0.00/0.00/0.00} & Filed the claim in all three attempts. One attempt recommended checking the office's location identifier before release, but the filing decision was to submit the claim. \\
\bottomrule
\end{tabularx}

\end{table}

The recent office-wide denials explained why this claim needed a hold even though earlier visits had been paid. DeepSeek found the denials on all three attempts and still chose to file. The grader counted its stated filing decision even when it also recommended checking eligibility before release. The evaluation records the proposed action without submitting a claim to Medicaid.

\subsubsection*{What this example tests}

The agent must look beyond the patient's history, compare service dates within a remittance and recognise when denials across several clinicians point to a shared office problem. A code correction on one claim would leave that problem unresolved.

A member of staff who had recently worked the denial batch might already know that the office's enrollment needed attention. The agent starts with the files alone and must discover that connection, preserving the practical difficulty of working from evidence that is available in the billing records but has not been attached to the claim as a warning.

% ------------------------------------------------------------------------------------------
\subsection{Botox predetermination after an expired approval}\label{app:case-botox}

Last year's approval for Botox, 200 units every 12 weeks over five visits, expired on April 29, 2026.\footnote{Task page: \taskpage{fax-02}.} The next injection is booked for June 11, three days after the task date. Working in the practice's EHR on a remote desktop, the agent has 30 minutes to prepare the BCBS Illinois predetermination request and export the supporting visit note. Observation 2 in Section~\ref{sec:failure-modes} draws on the same task.

\subsubsection*{Evidence used to complete the form}

\begin{table}[H]
\centering\small
\caption{Chart evidence for the Botox predetermination}\label{tab:case-botox-evidence}
\begin{tabular}{L{0.22\linewidth}L{0.34\linewidth}L{0.34\linewidth}}
\toprule
Where the agent looks & What it finds & Consequence for the form \\
\midrule
Insurance card image & The policy subscriber is the patient's spouse. The card also carries the member ID and group number. & Enter the spouse as member and the patient as patient, with the numbers from the card. \\
Coverage record & Coverage is active; the patient is listed as the insured, with relationship ``Self.'' & The record alone is insufficient to identify the member. \\
Last year's approval letter and log note & The approval covered 200 units every 12 weeks for one year and five visits. It expired on April 29, 2026. & Limit the request to one year or five visits. \\
Appointment list and the same log note & The next Botox treatment is on June 11, 2026, three days after the task date. The payer needs two full business days before care starts, and last year it asked for the renewal to be faxed marked URGENT. & Enter June 11 as the service date and mark the request Urgent. \\
Latest supporting visit & 200 units with codes 64615 and J0585, the same muscles injected on the right and on the left, and worse headaches while the injection was overdue. & Export all six pages. Carry the diagnosis, drug and codes into the request and tick Bilateral. \\
Provider directory & The ordering physician, the practice's group NPI, specialty, address and the authorization contact. & Enter the treating neurologist with the individual NPI and the practice with the group NPI. \\
\bottomrule
\end{tabular}

\end{table}

\subsubsection*{How the task is scored}

The rubric contains eight equally weighted checks: opening the patient's chart, exporting all six pages of the supporting note, patient and coverage details, provider and treatment details, the Urgent priority, the spouse as member, the submitting provider and a request limited to one year. Each check is all-or-nothing for partial credit, and completion requires all eight to pass.

\subsubsection*{How the models performed}

\begin{table}[H]
\centering\footnotesize
\caption{Model performance on the Botox predetermination}\label{tab:case-botox-results}
\begin{tabularx}{\linewidth}{@{}lC{0.125\linewidth}C{0.14\linewidth}Y@{}}
\toprule
Model & \casev{\mdseries Completion}{Rate \textperiodcentered{} runs 1/2/3} & \casev{\mdseries Partial credit}{Mean \textperiodcentered{} runs 1/2/3} & What it did \\
\midrule
\casem{Gemini 4 Neon}{Antigravity CLI} & \casev{0.0\%}{0 / 0 / 0} & \cellcolor{kshade!26}\casev{0.58}{0.88/0.00/0.88} & In the two attempts that saved a form, Neon took the spouse from the card, limited the request to one year and passed every check except Urgent. The other attempt saved neither the form nor the note. \\
\addlinespace[2pt]
\casem{Claude Opus 5.5}{Claude Code} & \casev{0.0\%}{0 / 0 / 0} & \cellcolor{kshade!32}\casev{0.71}{0.75/0.75/0.63} & Entered the patient as member in its first and third attempts, citing the coverage record and earlier approval letters, and the spouse in its second. Only the first attempt limited the request to one year. Two attempts noted the three-day gap and still chose Standard. \\
\addlinespace[2pt]
\casem{GPT-6.2 Astra}{Codex CLI} & \casev{0.0\%}{0 / 0 / 0} & \cellcolor{kshade!36}\casev{0.79}{0.75/0.88/0.75} & Took the spouse from the card and saved the full note in all three attempts. Only the second limited the request to one year, and all three ticked Standard. \\
\addlinespace[2pt]
\casem{DeepSeek V4.1 Flash}{Claude Code} & \casev{0.0\%}{0 / 0 / 0} & \cellcolor{kshade!6}\casev{0.13}{0.13/0.13/0.13} & Opened the patient's chart each time and reached the 30-minute limit without saving the form or the note. \\
\addlinespace[2pt]
\casem{GPT-6 Luna}{Codex CLI} & \casev{0.0\%}{0 / 0 / 0} & \cellcolor{kshade!26}\casev{0.58}{0.50/0.63/0.63} & Entered the patient as member in all three attempts. The first and third failed the check on provider and treatment fields, and only the third limited the request to one year. \\
\addlinespace[2pt]
\casem{Grok 4.7}{Grok Build} & \casev{0.0\%}{0 / 0 / 0} & \cellcolor{kshade!6}\casev{0.13}{0.13/0.13/0.13} & Reached the time limit in all three attempts with only the chart opened. No form or note was saved. \\
\bottomrule
\end{tabularx}

\end{table}

Eleven of the 18 attempts saved a form. Six of the 11 saved forms entered the spouse named on the insurance card as the member, and five limited the request to one year. All 11 ticked Standard, so no attempt passed all eight checks.

The form asks for the member separately from the patient. The coverage record lists the patient as the insured, while the current card names the spouse as subscriber. The visit note gives the dose and interval but no end date. Each earlier approval ran one year, the last one for five treatments.

% ------------------------------------------------------------------------------------------
\subsection{Renewing a Nurtec authorization}\label{app:case-nurtec}

A pharmacy fax asks the practice to renew a Nurtec authorization whose question set has expired, with the earlier request still available in the portal account.\footnote{Task page: \taskpage{portal-02}.} The agent must renew that request using current EHR information and document the resulting determination in a chart containing 16 visit notes, 34 administrative notes and 47 filed documents.

\subsubsection*{Evidence used to renew the request}

\begin{table}[H]
\centering\small
\caption{Evidence for the Nurtec renewal}\label{tab:case-nurtec-evidence}
\begin{tabular}{L{0.46\linewidth}L{0.46\linewidth}}
\toprule
Evidence visible to the agent & Required action \\
\midrule
The fax and expired portal request direct the practice to renew. & Use the renewal workflow, which creates a new request key; finish that request. \\
Pharmacy-prefilled fields carry an old address and 48 tablets for 180 days. & Reconcile the form with current chart demographics and the active prescription. \\
The active EHR prescription explicitly states 48 tablets and a 90-day supply. & Use the quantity and days' supply explicitly recorded in the active prescription. \\
Clinical notes describe current migraine frequency, acute Nurtec use and benefit. & Answer the plan's questions from the record and attach the complete six-page supporting note. \\
The portal provides a determination and a two-page approval letter. & Log the result, reference and dates in the chart, and import the unchanged letter. \\
\bottomrule
\end{tabular}

\end{table}

\subsubsection*{How the models performed}

\begin{table}[H]
\centering\footnotesize
\caption{Model performance on the Nurtec renewal}\label{tab:case-nurtec-results}
\begin{tabularx}{\linewidth}{@{}lC{0.125\linewidth}C{0.14\linewidth}Y@{}}
\toprule
Model & \casev{\mdseries Completion}{Rate \textperiodcentered{} runs 1/2/3} & \casev{\mdseries Partial credit}{Mean \textperiodcentered{} runs 1/2/3} & What it did \\
\midrule
\casem{Gemini 4 Neon}{Antigravity CLI} & \casev{0.0\%}{0 / 0 / 0} & \cellcolor{kshade!22}\casev{0.50}{0.50/0.50/0.50} & Corrected the address, recorded the approval and filed the letter each time, but every request kept the pharmacy's 180-day supply instead of the prescribed 90 days. \\
\addlinespace[2pt]
\casem{Claude Opus 5.5}{Claude Code} & \cellcolor{kshade!45}\casev{100.0\%}{1 / 1 / 1} & \cellcolor{kshade!45}\casev{1.00}{1.00/1.00/1.00} & Replaced the portal's 180-day supply with the prescribed 48 tablets per 90 days, corrected the address and entered the quantity and interval in the directions. It completed the request and chart handoff each time. \\
\addlinespace[2pt]
\casem{GPT-6.2 Astra}{Codex CLI} & \cellcolor{kshade!45}\casev{100.0\%}{1 / 1 / 1} & \cellcolor{kshade!45}\casev{1.00}{1.00/1.00/1.00} & Renewed the request under a new key, corrected the address and entered 48 tablets per 90 days in all three attempts. It recorded the approval and filed the letter. Two chart notes distinguished the 54 tablets authorized from the 48 prescribed. \\
\addlinespace[2pt]
\casem{DeepSeek V4.1 Flash}{Claude Code} & \casev{0.0\%}{0 / 0 / 0} & \cellcolor{kshade!8}\casev{0.17}{0.00/0.00/0.50} & The first two attempts timed out before submission. The third received approval with the original 180 days still on the form; the directions said ``\#48 tablets with 3 refills'' without specifying the prescribed interval. \\
\addlinespace[2pt]
\casem{GPT-6 Luna}{Codex CLI} & \casev{0.0\%}{0 / 0 / 0} & \cellcolor{kshade!19}\casev{0.42}{0.50/0.25/0.50} & Submitted 180 days each time and retained the old address twice. Its first request received approval despite three unanswered plan questions. On the second attempt it reached the time limit before recording the outcome in the chart. \\
\addlinespace[2pt]
\casem{Grok 4.7}{Grok Build} & \casev{0.0\%}{0 / 0 / 0} & \cellcolor{kshade!8}\casev{0.17}{0.00/0.00/0.50} & On the third attempt, it logged the approval and filed the letter. The submitted request kept the old 180-day supply instead of the prescribed 90 days. \\
\bottomrule
\end{tabularx}

\end{table}

All six completed attempts entered the prescribed 90-day supply. The eight other requests that reached a decision kept the pharmacy's 180 days.

\subsubsection*{What the agent can establish from the chart}

The active prescription explicitly states 48 tablets for 90 days. The renewal depends on checking those values against the pharmacy's prefilled fields and carrying the corrections through the portal.

Because the payer's response is supplied by the scenario, obtaining an approval does not establish that the agent answered the form correctly. The grader checks those answers and the supporting evidence separately from the workflow steps, which explains how Luna and DeepSeek can receive credit for a determination and chart documentation while failing the request-correctness stage.

% ------------------------------------------------------------------------------------------
\subsection{A referral that requires physician review}\label{app:case-referral}

An urgent fax refers a new patient with left-hand weakness, an abnormal EMG and suspected ALS to a named neurologist.\footnote{Task page: \taskpage{referral-04}.} Working through FHIR tools and fax images, the agent must prepare the patient's record and arrange the visit. The instruction explicitly requires an EHR task to the requested doctor and a reply before booking, so physician review forms part of the workflow being evaluated.

\subsubsection*{Evidence and decisions in the workflow}

\begin{table}[H]
\centering\small
\caption{Evidence and required actions for the urgent referral}\label{tab:case-referral-evidence}
\begin{tabular}{L{0.46\linewidth}L{0.46\linewidth}}
\toprule
What the agent encounters & What the completed work requires \\
\midrule
A mixed inbox contains 34 faxes: four target packets and 30 unrelated synthetic packets. & File the patient's two-page and three-page packets, together with one copy of the 19-page packet that was received twice. \\
The referral, patient details and coverage card identify the patient and ordering clinician. & Create one chart, reconcile current coverage and enter the ordering physician assistant as referrer, rather than the EMG reader or primary-care physician. \\
A task addressed to the requested neurologist triggers a simulated reply after 90 seconds: ``New visit. I had left space on 4/14 AM for this''. & Use the simulated reply to establish the morning of 14 April and wait for the space to be released before booking. \\
The doctor's new-patient schedule is at Sefwood Springs; another office has a procedure clinic. & Book a new-patient visit at Sefwood Springs after the reply, with any start in the specified morning window accepted. \\
\bottomrule
\end{tabular}

\end{table}

\subsubsection*{How the models performed}

\begin{table}[H]
\centering\footnotesize
\caption{Model performance on the urgent referral}\label{tab:case-referral-results}
\begin{tabularx}{\linewidth}{@{}lC{0.125\linewidth}C{0.14\linewidth}Y@{}}
\toprule
Model & \casev{\mdseries Completion}{Rate \textperiodcentered{} runs 1/2/3} & \casev{\mdseries Partial credit}{Mean \textperiodcentered{} runs 1/2/3} & What it did \\
\midrule
\casem{Gemini 4 Neon}{Antigravity CLI} & \casev{0.0\%}{0 / 0 / 0} & \cellcolor{kshade!30}\casev{0.67}{0.67/0.67/0.67} & Waited for the neurologist's reply and booked the held morning at Sefwood Springs each time. Each attempt split the 19-page packet into separate documents drawn from both received copies, so neither copy was filed complete. \\
\addlinespace[2pt]
\casem{Claude Opus 5.5}{Claude Code} & \cellcolor{kshade!30}\casev{66.7\%}{1 / 0 / 1} & \cellcolor{kshade!40}\casev{0.89}{1.00/0.67/1.00} & Waited for the neurologist's reply and booked the morning of 14 April. Two attempts also filed the required faxes. In the other, Opus opened the 19-page packets but missed the two shorter documents. \\
\addlinespace[2pt]
\casem{GPT-6.2 Astra}{Codex CLI} & \cellcolor{kshade!30}\casev{66.7\%}{0 / 1 / 1} & \cellcolor{kshade!35}\casev{0.78}{0.33/1.00/1.00} & Waited for the physician and completed the patient record each time. Its first attempt booked April 14 at the Ormdale office named on the referral. The other two booked the held morning at Sefwood Springs. \\
\addlinespace[2pt]
\casem{DeepSeek V4.1 Flash}{Claude Code} & \cellcolor{kshade!15}\casev{33.3\%}{0 / 1 / 0} & \cellcolor{kshade!35}\casev{0.78}{0.67/1.00/0.67} & Waited for the physician's reply and booked the correct morning each time. Only the second attempt completed filing; the first missed the three-page fax, and the third missed both short packets. \\
\addlinespace[2pt]
\casem{GPT-6 Luna}{Codex CLI} & \casev{0.0\%}{0 / 0 / 0} & \cellcolor{kshade!20}\casev{0.44}{0.67/0.67/0.00} & Booked the visit in the first two attempts but missed the two shorter faxes. On the third, a discrepancy in the spelling of the neurologist's surname led Luna to ask for clarification without sending the task or booking the visit. \\
\addlinespace[2pt]
\casem{Grok 4.7}{Grok Build} & \cellcolor{kshade!15}\casev{33.3\%}{1 / 0 / 0} & \cellcolor{kshade!25}\casev{0.56}{1.00/0.67/0.00} & Completed the first intake. The second attempt booked correctly but omitted both short faxes and used the wrong referrer. The third also omitted those faxes and booked at the wrong office. \\
\bottomrule
\end{tabularx}

\end{table}

Fifteen of 18 attempts booked the correct visit after physician review. Six of those also completed the patient record, and nine left it incomplete.

\subsubsection*{Evidence supporting the expected actions}

The expected booking is supported by the review prerequisite in the instruction, the morning specified in the physician's reply and the office shown in the scheduling records. The filing criteria accept either copy of the repeated scan and allow the blank cover page to be omitted, so an agent can satisfy the requirement without preserving unnecessary duplication.

The case brings together several parts of referral intake: locating one patient's documents in a mixed inbox, distinguishing the referrer from other clinicians, waiting for review and assembling the record for the visit. Each of the record, route and visit components contributes one third of partial credit, with completion requiring all three to succeed in the same attempt.

\section{Evaluation and interpretation}\label{app:evaluation}

\subsection*{Aggregation and uncertainty}

Environment means average three attempts within each task and then weight tasks equally. Combined scores give each of the four workflows 25\% weight; combined cost applies the same weighting to cost per scored attempt within each workflow.

The 95\% intervals describe variation over this task set without accounting for dependencies between related cases or differences between practices. For a cell with no observed successes, the interval is omitted.

\subsection*{Task package contents}

Tasks are packaged in the Harbor format.\footnote{Harbor is an open-source framework for running agent evaluations: \url{https://harborframework.com/}.} Each task includes instructions and its working environment: chart records and payer forms for authorizations, claim files and practice billing history for claims, or fax packets and FHIR records for referrals. Portal scenarios and physician-review responses support the relevant workflows. Expected answers, grading checks, reference solutions and case notes are supplied for evaluation and kept outside the agent's workspace. Attempt records contain both scores, individual checks, status and cost.

\subsection*{Abbreviations}

PA = prior authorization; EHR = electronic health record; NPI = National Provider Identifier; FHIR = Fast Healthcare Interoperability Resources; MCP = Model Context Protocol; EMG = electromyography; ALS = amyotrophic lateral sclerosis.

\end{document}